\documentclass{getwriting}

\title{An EEG foundation model trained on 250,000 hours of clinical recordings from a single epilepsy center}

\author[1]{Maximilian Kalcher}
\author[2]{Mario Tachikawa}
\author[3]{Murezi Capaul}
\author[3]{Kristina Koenig}
\author[3]{Debora Ledergerber}
\author[1]{Mehmet Fatih Yanik}
\author[3, 4]{Lukas Imbach$^{\dagger}$}
\author[3, 4]{Tena Dubcek$^{\dagger}$}
\affil[1]{\footnotesize ETH Zurich, Department of Information Technology and Electrical Engineering}
\affil[2]{\footnotesize ETH Zurich, Department of Computer Science}
\affil[3]{\footnotesize Swiss Epilepsy Center, Klinik Lengg, Zurich}
\affil[4]{\footnotesize ETH Zurich, Department of Health Sciences and Technology}
\affil[$\dagger$]{\footnotesize These authors contributed equally as senior authors.}

\begin{document}
\maketitle

\begingroup
\renewcommand{\thefootnote}{}%
\footnotetext{Correspondence: mkalcher@ethz.ch, tena.dubcek@kliniklengg.ch}
\endgroup

     
\begin{abstract}
\noindent\textbf{Background.} Electroencephalography (EEG) is central to diagnosing epilepsy and other neurological diseases, yet laborious to read and only moderately reproducible between experts. Foundation models could ease this burden by learning one representation reusable across many clinical tasks. Existing models, however, are limited in pretraining scale, commonly rely on EEG-specific architectures and are often evaluated on data seen in pretraining. \\[-10pt]

\noindent\textbf{Methods.} We pretrained a generic hierarchical vision transformer (EPI-250K), without EEG-specific tokenizers, by joint-embedding prediction on approximately 250,000 hours of clinical EEG from 8,352 patients at one epilepsy center\textemdash to our knowledge the largest single-site EEG pretraining corpus. During pretraining, montages were reduced to six regional averages, each encoded separately and located by scalp coordinates. EPI-300K added 50,000 hours of generated paroxysmal EEG. Both models were evaluated frozen against five open foundation models on 21 public tasks unseen in pretraining. \\[-10pt]

\noindent\textbf{Results.} Both models exceeded the strongest comparator REVE (92 datasets) in mean balanced accuracy (0.531 and 0.533 vs 0.528), and together had the highest AUROC on 5/9 clinical tasks, most clearly for Parkinson disease classification (0.802 vs 0.772 for next-best BIOT). EPI-250K retained 93\% of full-montage accuracy with one electrode (REVE 90\%), and both models encoded less patient identity (identification accuracy 0.59 and 0.62 vs REVE 0.92). Generated data improved seizure discrimination (balanced accuracy $+0.038$, AUROC $+0.053$, AUPRC $+0.058$, all $P\le0.005$) as much as oversampling the real paroxysmal events (seizures and epileptiform discharges) from which they were generated, and was better for event and schizophrenia classification. \\[-10pt]

\noindent\textbf{Conclusions.} A generic transformer pretrained at single-site scale is competitive with specialized multi-site EEG models and generalizes across institutions. Raising the share of rare paroxysmal events in pretraining strengthens their encoding. The representation is a plausible basis for epilepsy diagnosis, syndrome classification and seizure annotation, and prognosis in neurodegenerative disease. We release the weights, evaluation framework and preprocessing tools.
\end{abstract}


\section{Introduction}

Epilepsy is a chronic brain disorder characterized by recurrent, unprovoked seizures caused by sudden bursts of abnormal electrical activity in the brain. It affects about 50 million people worldwide~\cite{who2024}, and about one third of patients do not respond to medication~\cite{kwan2000}. Electroencephalography (EEG) remains the primary tool for its diagnosis and treatment planning, yet specialists who read it are scarce, with many low-income regions having less than a tenth of the neurological workforce of high-income countries~\cite{whoatlas2017}. The use of continuous EEG monitoring has grown more than tenfold in a decade in one national series~\cite{hill2019}, and reading it is slow: a trained reader needs about 38 minutes per 24 hours of continuous recording~\cite{moura2014}, and a median of 12.5 minutes for a single standard routine recording~\cite{brogger2018}. Even with standardized criteria, raters classified individual sharp transients as epileptiform or not with about 90\% accuracy~\cite{kural2020}. Expert agreement is also only moderate, on a scale where 0 is chance and 1 is perfect: about 0.58 for seizures~\cite{halford2015}, 0.49 for individual interictal epileptiform discharges~\cite{jing2020}, and similarly low agreement in other expert panels~\cite{bagheri2017}. Such variability limits any automated system’s measurable agreement with a single expert, motivating consensus-based reference standards~\cite{nascimento2022} and automated support that applies one consistent standard to every recording.
\par
Most AI systems for EEG interpretation are trained with expert labels for a single task, which limits them where labels are scarce and prevents generalization beyond the setting they were trained on. Within that setting, however, they set a high bar: SpikeNet2, trained on 13,523 patients, detects epileptiform discharges with an area under the receiver-operating-characteristic curve (AUROC) of 0.973~\cite{li2025}. ProtoPMed-EEG raised reader accuracy from 47 to 71 percent~\cite{barnett2024}. ENCEVIS has reached clinical use for seizure detection~\cite{furbass2015} and Persyst detects seizures in long-term monitoring about as well as expert readers~\cite{scheuer2021}. SCORE-AI, trained on 30,493 recordings annotated by 17 experts using the standardized SCORE terminology~\cite{beniczky2013,beniczky2017}, classifies routine recordings into several diagnostic categories at the level of human experts~\cite{tveit2023}, and automated discharge detection supervised by experts has matched conventional reading in less review time~\cite{kural2022}.
\par
Foundation models take a different route. A single model is first pretrained on large amounts of unlabeled recordings to map the signal into a general latent space. The model's embeddings are then used for many downstream tasks, such as seizure detection or sleep staging, often by fitting only a simple classifier on them with few labels per task. Foundation models have different training objectives depending on the training data. The most common training objective hides part of the recording and trains the model to reproduce the missing values. For EEG this is a misdirected target, since much of the raw voltage is stochastic noise, whereas clinical meaning lies in structure over time, such as the rhythms of sleep. Joint-embedding predictive architectures (JEPA) instead predict the embedding of the hidden segment rather than its waveform, so that unpredictable detail is discarded while that structure is retained~\cite{lecun2022,assran2023}.
\par
Beyond the objective, recent EEG foundation models differ in how much they constrain the representation of the signal. BIOT~\cite{yang2023} and LaBraM~\cite{jiang2024} represent short segments as tokens derived from their frequency content, computed by a fixed transform in BIOT and by a separately pretrained codebook in LaBraM. EEGPT~\cite{wang2024} adds further structure by combining masked reconstruction with alignment to a slowly updated copy of itself, and CBraMod~\cite{wang2025} by separating attention into spatial and temporal stages, so-called factorized attention. REVE~\cite{elouahidi2025}, currently the strongest on clinical benchmarks (\autoref{tab:table1}), instead adds information at the input, supplying each electrode's three-dimensional (3D) scalp position so that one model accepts any electrode layout. Such built-in structure helps most when training data are scarce, and in EEG they are: the largest openly described pretraining corpus is about 61,000 recording-hours, reached only by pooling many hospitals~\cite{elouahidi2025}, far below the regimes in which image and text models made their largest gains. A second limitation concerns evaluation: models are often pretrained and evaluated on overlapping parts of the Temple University Hospital corpus~\cite{obeid2016}, so reported accuracy may partly reflect prior exposure to the test cohort~\cite{kuruppu2026}.

Even a large corpus leaves some material under-represented. In language and vision, data generated by strong models are increasingly used for pretraining~\cite{gunasekar2023}, and in medicine conditional generative models have improved diagnostic accuracy for under-represented subgroups~\cite{ktena2024}. Whether this transfers to the pretraining of clinical EEG foundation models, where scarcity lies in pathological events rather than in patient groups, has to our knowledge not been tested. Paroxysmal activity (seizures and the epileptiform discharges between them) makes up a vanishing fraction of recorded hours, although it carries most of the diagnostic weight in epilepsy. A model trained without labels learns mostly from what is common in its data, so these rare events may be represented poorly~\cite{udandarao2024}. Showing the model these events more often should sharpen their encoding without new patients or labels, improving seizure and epileptiform-event discrimination while leaving tasks that rest on abundantly represented activity, such as sleep staging, largely unchanged. This can be done by repeating the events to weight them more, by modifying them with simple transformations, which are more likely to distort EEG physiology, or by varying them with a generator learned directly from the data.

Here we pretrain a generic hierarchical vision transformer with a JEPA objective on approximately 250,000 recording-hours from 8,352 patients at a single epilepsy center (EPI-250K), to our knowledge the largest single-site EEG pretraining corpus reported. We then add 50,000 hours of generated paroxysmal EEG to the pretraining corpus (EPI-300K), evaluate both models on public benchmarks entirely out of distribution against the strongest open foundation models, and release the weights, training kernels, evaluation framework and preprocessing tools.

\section{Methods}

\subsection{Data sources and ethics}
All data were recorded between 2003 and 2025 at the Swiss Epilepsy Center (Klinik Lengg, Zurich), a single tertiary epilepsy center. Retrospective use of pseudonymized recordings was approved by the cantonal ethics committee of Zurich (KEK-ZH-2019-00890) and conducted in accordance with the Declaration of Helsinki. The pretraining corpus comprises 251,947 recording-hours from 8,352 patients: clinical scalp EEG from multi-day video-EEG monitoring (17,867 recordings, 1,819 patients, 193,365 h), regular long-term monitoring (4,200 recordings, 3,199 patients, 46,600 h) and 20--30-minute routine outpatient EEG (37,433 recordings, 6,476 patients, 11,082 h), plus 900 hours of stereo-EEG.

\subsection{Preprocessing}
Signals were band-pass filtered (1--100 Hz), notch filtered at 50 and 100 Hz, resampled to 250 Hz. The encoder standardizes each channel of each input window to zero mean and unit variance. The codec (Section 2.4) instead scales each channel by a robust measure of its spread (median and median absolute deviation) and clips only extreme values, so that epileptiform spikes are not flattened as outliers (Supplement~S6).
\par
To standardize montages across two decades of archives, we averaged the electrodes of each region into six cortical channels (frontal, central, left temporal, right temporal, parietal, occipital). An ocular and a cardiac channel were derived as well, but used only by the generative model, not by the encoder. Four of the six cortical channels pool electrodes across both hemispheres and only the two temporal channels are lateralized (see Discussion). Pretraining and internal benchmarks use these six regional channels, evaluation on public datasets uses all recorded electrodes encoded individually at their own scalp positions (Section 2.6).
\par
During pretraining, windows were randomly cropped to 5, 15 or 30 s (as downstream segments vary in length) at the native sampling rate, without time-stretching, and zero-padded at the tail to the encoder's fixed input of 8,000 samples (32 s). Padded regions were not masked out of the pretraining objective; a variant that drew prediction targets only from real signal did not change downstream results (Supplement S16). At evaluation, embeddings were pooled over real signal only.

\subsection{Model}
\begin{figure}[p]
\centering
\makebox[\textwidth][c]{\includegraphics[width=0.95\textwidth]{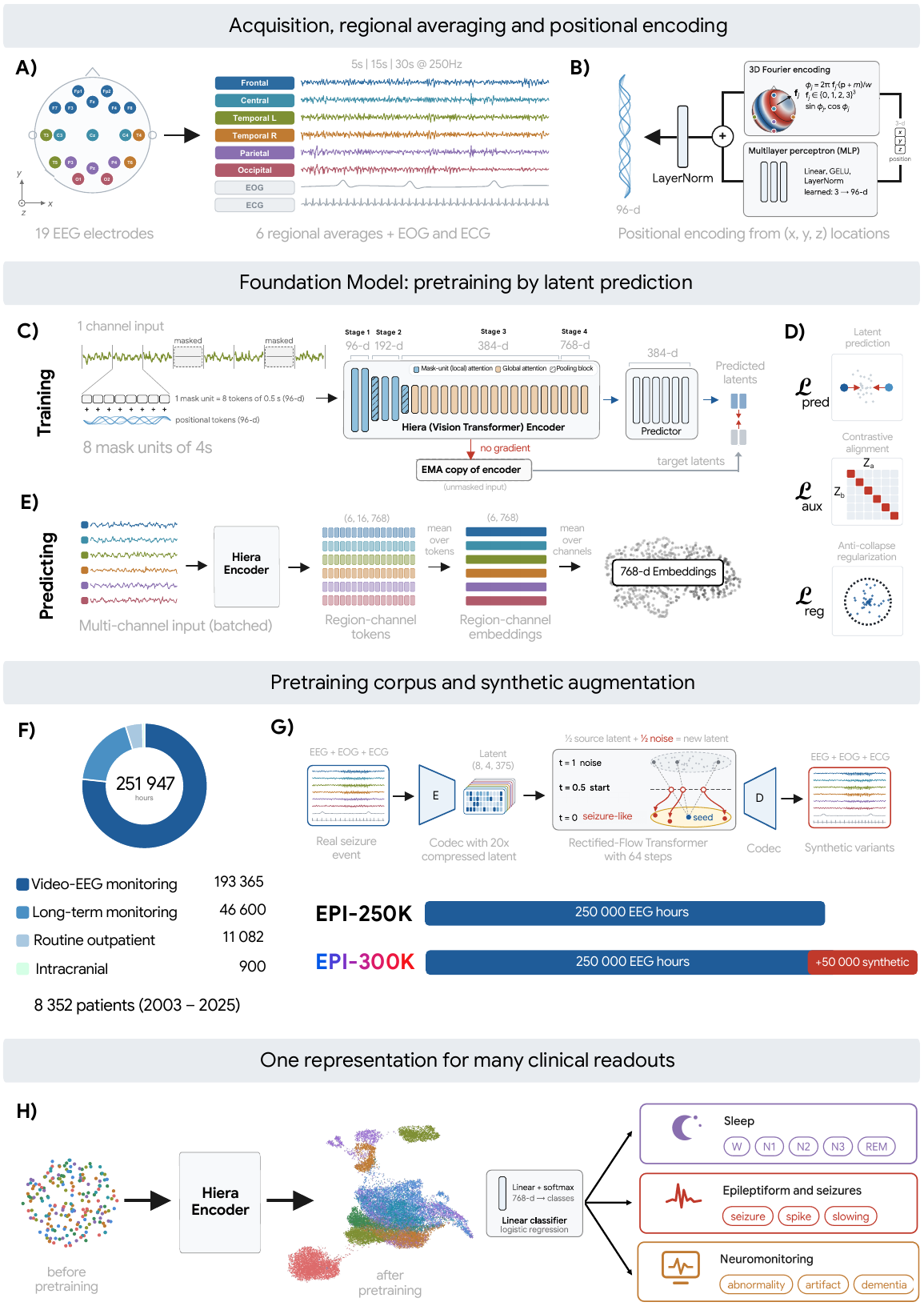}}
\caption{Overview of EPI-300K. \textbf{(A)} A 19-channel montage is reduced to six regional averages, in 30-second windows at 250 Hz; the ocular and cardiac channels (gray) are used only by the generative model. \textbf{(B)} Each channel is located by 3D Fourier positional encoding of its $(x,y,z)$ scalp coordinate combined with a multilayer perceptron. \textbf{(C)} Pretraining by latent prediction: single-channel input is divided into mask units and encoded by Hiera, with targets from an exponential moving average copy of the encoder. \textbf{(D)} Three objective terms: JEPA prediction ($\mathcal{L}_{pred}$), an anterior/posterior contrastive term ($\mathcal{L}_{aux}$), and SIGReg anti-collapse ($\mathcal{L}_{reg}$). \textbf{(E)} At inference, multi-channel input yields 768-dimensional embeddings. \textbf{(F)} Corpus: 251,000 hours from 8,352 patients. \textbf{(G)} A flow model generates synthetic variants of real paroxysmal events, extending EPI-250K to EPI-300K. \textbf{(H)} One frozen representation supports many clinical readouts.}
\label{fig:figure1}
\end{figure}

The architecture is deliberately generic, chosen for one property of EEG: structure at very different timescales, from spikes lasting tens of milliseconds to rhythms lasting seconds. We therefore used Hiera~\cite{ryali2023} (\autoref{fig:figure1}), a hierarchical transformer that progressively merges many small patches into fewer, larger ones and so reads the input at several resolutions. Although developed for images, nothing in it is image-specific, and it trains considerably more cheaply than a standard transformer of comparable accuracy, spending most of its depth at reduced width and restricting attention to local windows where tokens are most numerous. We use its base configuration purely as an encoder, trained by latent prediction rather than masked reconstruction. Inputs are split into 125-sample (0.5-s) patches. The four stages have depths 2/3/16/3, widths 96/192/384/768 and 1/2/4/8 attention heads (96 dimensions each), and carry 64/32/16/16 tokens per 32-s window, with tokens merged only at the first two stage boundaries and attention local in the early stages and global in the later ones. The encoder has 50.5 million parameters, about 112 million with the predictor and auxiliary heads used only in pretraining.
\par
To make training at this scale affordable, we rewrote the backbone's kernels to fuse many small accelerator operations into fewer large ones. This leaves the computation unchanged (training loss within $5\times10^{-3}$ of the reference implementation at 16-bit precision, bf16) and speeds up training 2.37-fold for Hiera's original configuration, which encodes all channels jointly, up to 8.46-fold on our per-channel model (whose speed is limited by the overhead of launching small operations rather than by arithmetic), and about 1.5-fold for the complete training stack including data loading and inter-device communication. The implementation is released as \href{https://pypi.org/project/hiera-optim/}{hiera-optim}.
\par
The backbone is applied to one channel at a time: the electrode's position encoding is added to the channel's patch tokens, each channel is encoded into its own embedding, and the per-channel embeddings are averaged into a single embedding of the input window. Following REVE~\cite{elouahidi2025}, electrode positions are encoded by Fourier features on the three spatial axes: sines and cosines of all combinations of 4 frequencies per axis (multiples 0 to 3 of a base frequency; Supplement~S2), truncated to 96 dimensions to match the width of the patch tokens to which they are added, summed with a projection of the coordinates by a small learned multilayer perceptron (MLP). During pretraining, each regional channel was labeled with the position of one of its electrodes, drawn at random for every training example and slightly perturbed by Gaussian noise (standard deviation 0.03, unit head radius), and at inference with the mean position of its electrodes. The signal itself was always the regional average. Only its position label varied, so the position encoding is trained on many real scalp positions rather than on six fixed points, as needed at evaluation, where every electrode is encoded at its own position (Supplement~S2).

\subsection{Generating Synthetic EEG}
To increase the share of paroxysmal activity in pretraining (Introduction), we generated synthetic variants of real events with a two-stage pipeline: a codec that compresses EEG and a generator that operates on the compressed signal. 
\par
Raw voltage is impractical for generation, since a 30-s channel at 250 Hz has 7,500 samples, few of them individually meaningful. The \textbf{codec}, an autoencoder whose design follows neural audio codecs~\cite{zeghidour2022,defossez2023,kumar2023}, compresses each channel independently with shared weights, thus keeping it indifferent to montage too. It uses periodic Snake activations suited to oscillatory signals~\cite{ziyin2020}, weight-normalized convolutions for stable training, residual units with dilations of \{1,3,9\} to widen temporal context, strided resampling, and a bottleneck regularized toward a smooth distribution. It downsamples each 30-s channel 20-fold in time, to a latent of $4\times375$ values, and reconstructs it at about 13 dB scale-invariant signal-to-distortion ratio (SI-SDR; Supplement~S6).
\par
The \textbf{generator} is a rectified-flow transformer~\cite{lipman2023,liu2023,peebles2023}, a type of diffusion model (512 dimensions, 12 layers, 8 heads) that maps Gaussian noise to codec latents by integrating a learned velocity field. Trained on the same clinical corpus, it attends jointly over the eight channels and time, so that relationships between electrodes are preserved and no channel is generated in isolation. Sampling quality saturated at 64 integration steps (Supplement~S7).
\par
\begin{figure}[p]
\centering
\makebox[\textwidth][c]{\includegraphics[width=0.86\textwidth,trim=81pt 98pt 69pt 46pt,clip]{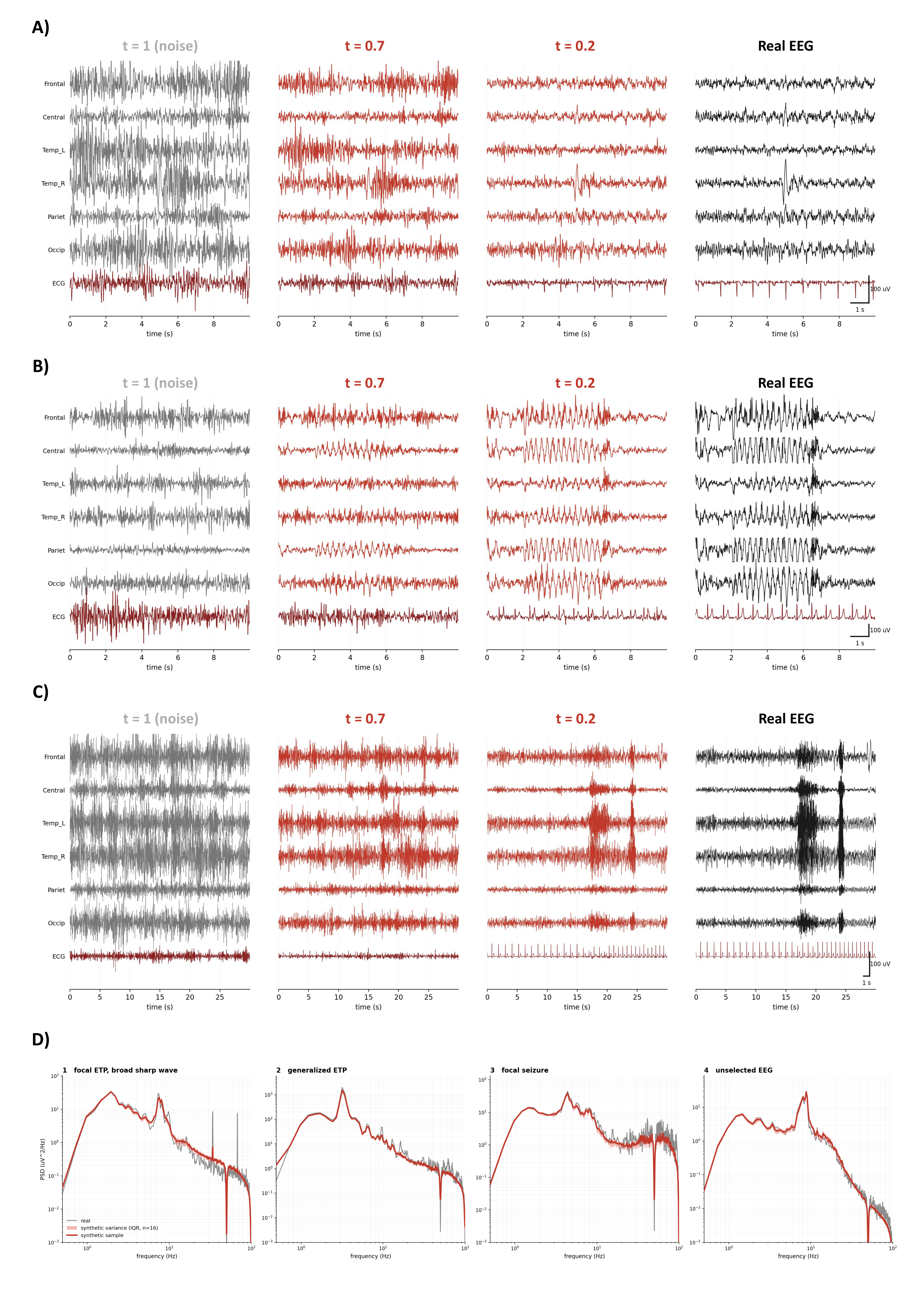}}
\caption{Generative flow trajectories for three clinical epileptiform events. Each panel shows six regionally averaged EEG channels with the cardiac channel beneath, at 250 Hz; scale bars 100 $\mu$V and 1 s. \textbf{(A)} Focal epileptiform transient with a broad sharp wave, 10 s. \textbf{(B)} Run of generalized epileptiform discharges, 10 s. \textbf{(C)} Focal seizure, 30 s. Columns give the state of the rectified-flow generator along its integration path, from pure Gaussian noise ($t = 1.0$) to the real data: the flow ODE is inverted from the real event up to noise, then integrated back, decoding at each point. For the synthetic training corpus the generator is not run from noise: a real annotated event is carried only partway toward noise, to edit strength $t = 0.5$, then integrated back to $t = 0$, so every generated window is fully denoised and inherits a real event's morphology while varying its expression. \textbf{(D)} Power spectral density of real (gray) and generated (red) segments for the three event classes above and for unselected EEG, on logarithmic axes in $\mu$V$^2$/Hz; the shaded band is the interquartile range across 16 generated variants. The codec and the generator, their evaluation, and their known limits are described in Supplement~S6 and Supplement~S7.}
\label{fig:figure2}
\end{figure}

Rather than sampling from pure noise, which yields EEG resembling the corpus but no particular subject or event, we edited real events with SDEdit~\cite{meng2022} (\autoref{fig:figure2}). A source event's codec latent is mixed with fresh Gaussian noise and integrated back with the learned flow. The mixing proportion sets the amount of change, and each noise draw gives a different variant. We fixed the edit strength at 0.5 (halfway to noise) before generation. Across strengths 0.2--0.7, correlation with source event decreased steadily (0.75 at 0.5) but seizure-relevant signal survived, as a classifier trained on edited windows transferred equally well to real recordings (Supplement S7). Editing tends to preserve coarse morphology while resampling finer detail, yielding variants of one real event rather than a generic recording. Although nothing constrains which features survive, a classifier trained only on generated seizures reached about 96\% of the performance of one trained on real seizures, both tested on real data (Supplement~S8).
\par
Source events were 64,290 annotated paroxysmal events from our corpus, selected by exact match of the clinical annotation text against seizure (including its German equivalent), epileptiform transient and spike-wave, giving a pool that is roughly three quarters interictal and one quarter ictal. Since annotations vary in length, we took the 30 s centered on each one. Generated windows were rescaled to the amplitude of the real source events (standard deviation 2.816 across the six scalp channels), so that their characteristic high-voltage morphology is preserved rather than normalized away. About 93 noise draws per source event gave 6 million windows, or 50,000 recording-hours, which were added to the pretraining mixture at eight times their nominal weight, so that each synthetic window was drawn about eight times more often than its share of the corpus alone would imply.

\subsection{Pretraining the EPI foundation model}
Pretraining combines three objectives, with weights 1 (prediction), 1 (contrastive) and 0.3 (regularizer; Supplement~S1). In \textbf{joint-embedding prediction}, a predictor (6 layers, 384 dimensions) infers the embeddings of two randomly chosen 4-s segments (two of the eight mask units) from the remaining six, rather than their waveforms. Predicted embeddings are compared with target embeddings of the same segments, computed from the full signal by an exponential-moving-average copy of the encoder (momentum 0.996 to 1.0 over training). Comparing embeddings rather than raw samples avoids rewarding the model for reproducing unpredictable details, e.g. noise. The \textbf{contrastive term} requires anterior- and posterior-electrode views of the same recording to map close together, and views of different recordings to stay apart. Prediction alone is trivially solved by mapping every input to the same point. The contrastive term prevents this by keeping different recordings apart, but still lets embeddings crowd into a few directions. The regularizer SIGReg~\cite{balestriero2025} prevents this by pushing them to spread out evenly in all directions. It tests random one-dimensional projections of the embeddings against a Gaussian with the Epps--Pulley statistic~\cite{epps1983}, at a cost linear in batch size and embedding dimension.
\par
We pretrained two models, each three times: EPI-250K on the real 250,000-hour corpus, and EPI-300K on the same corpus plus the 50,000 generated hours, with random seeds and all other settings identical. A third arm tested whether any gain comes from the new variety the generator adds or simply from seeing paroxysmal events more often. This oversampling arm, also pretrained three times, added 64,290 real source windows instead of generated ones, each repeated 747 times, matching the exposure of their approximately 93 generated variants at eight-fold weight. 
\par
Pretraining ran for about 200,000 steps at the Swiss National Supercomputing Center (CSCS) on four NVIDIA GH200 accelerators, with a global batch of 2,048 (512 per device) on bf16 mixed precision and compiled execution. For optimizers we use Muon for weight matrices and AdamW for all other parameters.

\subsection{Evaluation protocol}
Every result is obtained with frozen weights: after pretraining, a model is never updated again, and each task is learned by fitting a logistic regression to its embeddings. This measures the quality of the learned representation rather than the capacity of a task-specific network, and is applied identically to every model compared.
\par
The \textbf{public benchmark} comprises 21 tasks. Sixteen are taken from NeuralBench-EEG v1.0~\cite{banville2026}, an independently maintained collection of public EEG datasets, through its own extraction registry: disease classification from resting EEG (Parkinson disease, dementia, schizophrenia, major depression), cognitive state (mental arithmetic, mental workload), and non-clinical brain-computer-interface and event-related-potential paradigms. Five further clinical tasks, mostly related to epilepsy, were converted from the Temple University Hospital corpus: abnormality, six-class event classification, artifact, seizure and background slowing (sources in Supplement~S14). The \textbf{internal benchmark} comprises nine tasks from video-EEG recordings of our center with routine free-text clinical annotation, held out from pretraining at the patient level: five-class sleep staging, six binary discriminations between seizure, spike, artifact, wake and sleep segments, eight-class artifact typing and seven-class clinical event typing (Supplement~S11). The internal benchmark is thus in distribution for our models and out of distribution for every comparator. Its recordings exist only as the six regional averages, so every model received those: REVE with each region's centroid as its position, and models that address channels by name with each region labeled as its central electrode (Fz, Cz, T3, T4, Pz, O1).
\par
All recordings are resampled into a common 250-Hz cache, and all models see the same five patient-grouped cross-validation folds, so that no patient appears in both training and test data. On the public benchmark each model receives every electrode it can place, individually: our models and REVE the same shared set, and the other comparators every electrode their channel vocabularies support. The frozen model produces one embedding per input window, on which the logistic regression is fitted. We report balanced accuracy, AUROC and the area under the precision-recall curve (AUPRC), averaged over pretraining runs. Differences between the pretraining arms were tested with unpaired Welch t-tests across the three runs per arm (Supplement S12), with a paired analysis as a sensitivity check (Supplement S13). On imbalanced tasks we emphasize the threshold-free AUROC, since threshold-dependent metrics are unstable for rare positive classes. This matters most for seizures, whose balanced accuracy varied substantially between pretraining runs. AUROC in turn understates the false-alarm burden under strong imbalance, so we also report seizure discrimination, including AUPRC, on the official Temple train and test split, where seizures have their natural prevalence of about 6\%, for comparability with published work. A secondary analysis progressively removes electrodes.

\section{Results}\label{results}
We compared EPI-250K and EPI-300K with five openly released EEG foundation models (\autoref{tab:table1}), all evaluated frozen with the protocol described above. None of the public benchmark datasets entered our pretraining, which is not the case for all comparators.

\subsection{Both models outperform existing foundation models on average}
On the 21 tasks of the public benchmark, both of our models scored narrowly above REVE in mean balanced accuracy (EPI-250K 0.531, EPI-300K 0.533, REVE 0.528) and ahead of EEGPT (0.518), LaBraM (0.514), BIOT (0.498) and CBraMod (0.491; \autoref{tab:table2}). The margin over REVE was about 3.6 times the run-to-run standard deviation of the aggregate for EPI-250K (0.0010) and 4.4 times for EPI-300K (0.0013). Across the nine clinical tasks in \autoref{tab:table2} (five Temple tasks, classification of Parkinson disease, schizophrenia, depression, dementia), one of our models reached the highest AUROC on five (seizure, events, Parkinson disease, schizophrenia and depression), REVE on three (abnormality, artifact, dementia) and CBraMod on one (background slowing). Our leads were small, at most 0.011, except for Parkinson disease, where EPI-300K reached 0.802 against 0.772 for the best comparator (BIOT) and 0.694 for REVE. CBraMod's lead on background slowing was large (0.940 against 0.886). For seizure discrimination only EPI-300K led (0.712, LaBraM 0.711), whereas EPI-250K (0.659) fell below REVE (0.682), CBraMod and LaBraM. On the official Temple seizure split (43 held-out patients, seizure prevalence about 6\%), both of our models had higher balanced accuracy (EPI-300K 0.686, EPI-250K 0.678) and AUPRC (0.191 and 0.210) than every comparator (at most 0.652 and 0.160), and EPI-300K had the highest AUROC (0.764, against 0.759 for REVE; Supplement S17). EPI-300K was ahead of EPI-250K on six of the nine clinical tasks, including the paroxysmal tasks (seizures and events).
\par
\begin{figure}[p]
\centering
\makebox[\textwidth][c]{\includegraphics[width=0.86\textwidth]{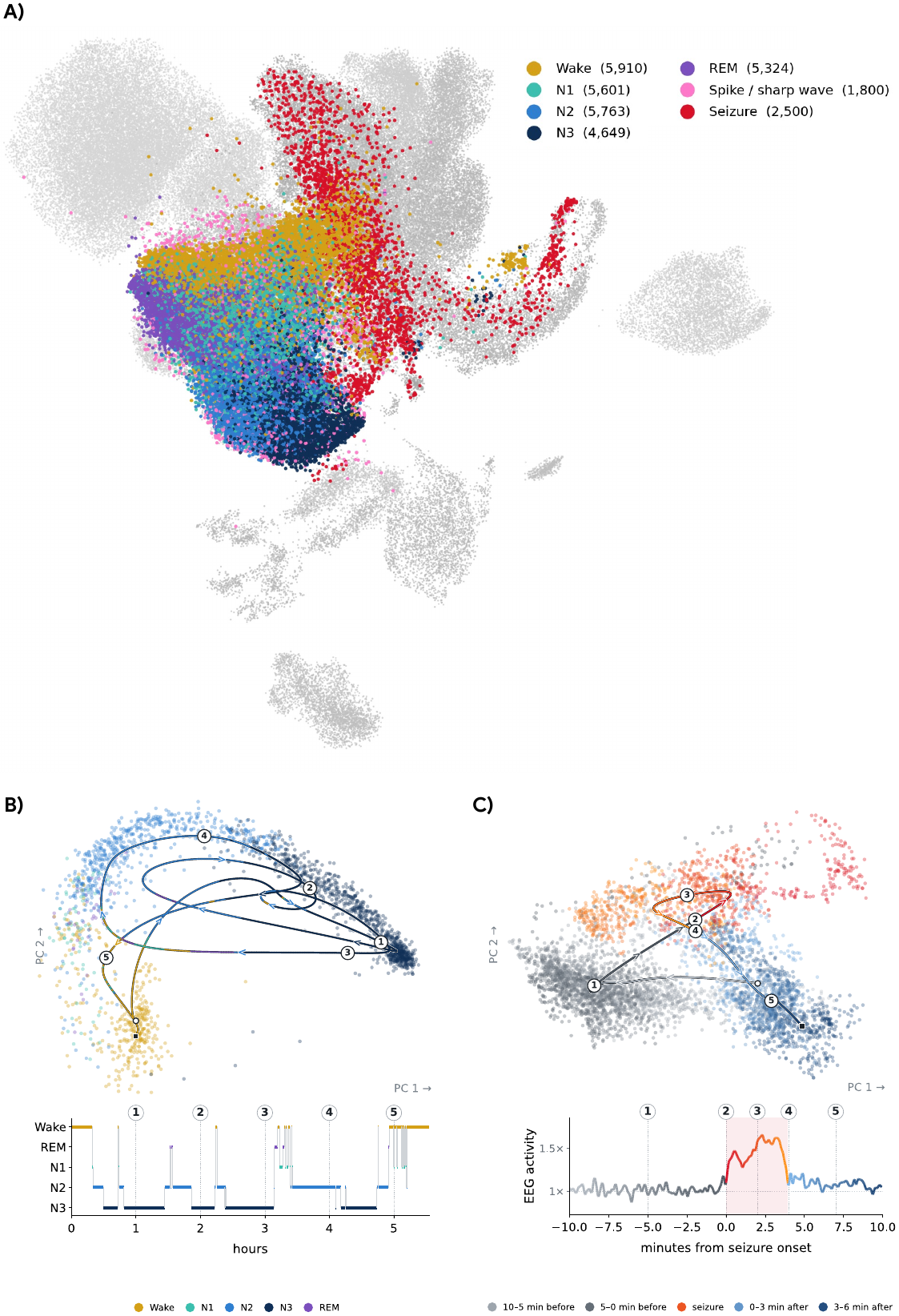}}
\caption{(A) Structure of the frozen EPI-300K representation. Two-dimensional UMAP projection (80 neighbors, minimum distance 0.9) of the embeddings of 141,580 thirty-second EEG windows. Gray points are all windows; colored points are the subset carrying a clinical annotation, with counts given in the legend. No labels were used at any stage of pretraining and the projection itself is unsupervised, so the organization shown is a property of the learned representation rather than of any fitted classifier. (B) One night (5.5 hours) of video-EEG monitoring from one patient. Each point is the embedding of a 30-second window, with windows starting every 10 seconds, colored by clinically scored sleep stage and projected onto the first two principal components of that night's embeddings. (C) One seizure in a stereo-EEG recording, from 10 minutes before to 10 minutes after clinical onset. Each point is a 10-second window and projected onto the first two principal components. Below, EEG activity: line length (summed absolute sample-to-sample change per second) of each contact relative to its own pre-seizure median.}
\label{fig:figure3}
\end{figure}

On the internal benchmark, EPI-300K reached the highest AUROC on all nine tasks and the highest mean (balanced accuracy 0.726, AUROC 0.884), ahead of BIOT (0.708, 0.870) and REVE (0.692, 0.859). On five-class sleep staging, EPI-300K reached a balanced accuracy of 0.801 and an AUROC of 0.957 (\autoref{tab:table2}). An unsupervised projection of the frozen EPI-300K embeddings of 141,580 30s-windows shows how clinically annotated windows are organized without any labels having been used in pretraining (\autoref{fig:figure3}).

\subsection{Performance is largely retained with fewer electrodes}
Reducing each montage from its full electrode set to 8, 4, 2 and 1 randomly chosen electrodes (five random subsets per size), EPI-250K retained 98.6, 97.4, 96.4 and 93.0\% of its full-montage accuracy, against 98.3, 96.1, 93.3 and 90.1\% for REVE (means over three pretraining runs; Supplement Table S17.1). The two were level at eight electrodes, and our lead widened as further electrodes were removed; with a single electrode, EPI-250K scored higher on 17 of the 21 tasks. This is consistent with how models are built. Ours encodes each electrode separately and averages the results, so removing electrodes only changes the average. REVE encodes all electrodes jointly, so missing ones give an input unlike those seen in training.

\subsection{Embeddings contain less patient-specific information}
EEG is nearly as individual as a fingerprint, so a representation can carry who was recorded as well as what the recording shows. This inflates any evaluation not grouped by patient and makes representations harder to share. Patient-grouped folds prevent testing on training patients but do not reveal how much identity a representation carries, so we measured it directly on 11 datasets with the framework of Lin et al.~\cite{lin2026}. A linear probe identified the individual patient from frozen embeddings well above chance, with a balanced accuracy of 0.594 for EPI-250K and 0.619 for EPI-300K, against 0.919 for REVE (chance level 1/N for N subjects: 0.016 on average across the 11 datasets, at most 0.034), and both of our models were lower than REVE on all 11 datasets. As a stricter test, we removed the directions in the embedding that best separate patients and probed again (Supplement S9); identification then fell to 0.032 and 0.046, against 0.075 for REVE.
\par
EPI-300K carried slightly more identity than EPI-250K, on both metrics and on 10 of the 11 datasets. This is expected, since the generated corpus edits real events from real patients and so reintroduces patient-specific structure. The effect is small, rests on one pretraining run per model, and leaves the gap to REVE (0.30 to 0.33 in probe accuracy) essentially unchanged.

\subsection{Adding synthetic EEG improves seizure classification}
Adding the 50,000 generated hours, with everything else unchanged, improved seizure discrimination on all three metrics: balanced accuracy by 0.038 ($P=0.005$), AUROC by 0.053 ($P=0.001$) and AUPRC by 0.058 ($P=0.0005$), with every run trained with generated data above every run without. Oversampling the real source events gave the same seizure gain (AUROC 0.711 against 0.712, $P=0.74$), but scored lower than generated data on event and schizophrenia classification (balanced accuracy 0.568 against 0.597, $P=0.031$, and 0.595 against 0.620, $P=0.039$). Neither changed the 21-task mean (Supplement~S12).

\section{Discussion}
\label{sec:Discussion}
We pretrained EPI-250K on approximately 250,000 hours of EEG from a single epilepsy center. EPI-300K added 50,000 hours of paroxysmal EEG generated by a flow-based model, to offset the scarcity of clinically critical events. Evaluated frozen on 21 out-of-distribution public tasks, both our models reached a higher mean balanced accuracy than any comparator, narrowly ahead of REVE, with the clearest advantage on Parkinson disease. Both generating and oversampling real data improved seizure classification, but generating outperformed oversampling on event and schizophrenia classification. EPI-250K retained accuracy better than REVE as electrodes were removed, and both models encoded markedly less patient identity.
\par
These results suggest that spectral tokenizers, factorized attention and other EEG-specific machinery inside the network are not necessary for strong clinical representations at this scale. Given a large and coherent corpus, a generic, compute-efficient backbone suffices, with domain knowledge entering only at the input through channel-independent and coordinate-based positional encoding. Channel-independent encoding with averaging also yields the robustness to fewer electrodes, since the representation accepts any electrode subset. However, encoding each channel separately  ignores relationships between brain regions, which matter clinically. The contrastive objective does not restore them, but aligns each region with the state of the whole recording, by requiring anterior and posterior views to map to nearby embeddings. As expected, a leave-one-out ablation found it the dominant term (0.051), whereas latent prediction, nominally the core of the approach, and the regularizer each contributed less than 0.01 (Supplement S16). This coupling did not reintroduce patient identity, suggesting that averaging raw signals within regions and embeddings across regions removes fine-grained cross-channel detail that helps identify individuals. The remaining state-level information evidently suffices for the downstream tasks. Because all models were evaluated frozen with a linear classifier, these comparisons isolate the quality of the pretrained representation rather than each architecture's capacity to adapt.
\par
The composition of the corpus may matter as much as its size. Unlike most EEG models, which are trained on 20-to-30-minute awake routine recordings, roughly 95\% of our corpus comes from continuous multi-day monitoring spanning full sleep-wake cycles. The model learned this structure, approaching expert agreement on five-class sleep staging (Cohen kappa 0.704 against an interrater value of 0.76 among human scorers, 95\% CI 0.71 to 0.81~\cite{lee2022}; Supplement~S15). The margin on Parkinson disease, our largest, may reflect pretraining on sleep EEG, as patients with Parkinson disease are often affected by sleep disorders such as rapid-eye-movement (REM) sleep behavior disorder and restless legs syndrome, and show altered sleep-EEG microstructure, including slower transitions between sleep stages~\cite{imbach2016}. Isolated REM sleep behavior disorder is a powerful early sign of neurodegeneration: in a multicenter study of 1,280 patients, an estimated 73.5\% phenoconverted to an overt neurodegenerative syndrome within 12 years~\cite{postuma2019}. In Parkinson disease, excessive daytime sleepiness is associated with a smaller overnight decline of slow-wave activity and reduced spindle frequency activity in non-REM sleep~\cite{schreiner2023}. We therefore speculate that the sleep-rich corpus contributes to the strong Parkinson-disease discrimination, which a sleep-stratified analysis could test.
\par
In language and vision, data generated by strong models have been used successfully in pretraining~\cite{gunasekar2023}. Our controlled ablation, in which the generated hours were the only variable changed between matched runs, shows that adding them improves seizure discrimination in clinical EEG. The oversampling control shows that the same exposure to the real source events does so to the same degree. We interpret the gain as increased exposure to an under-represented class of data. Generated paroxysmal events alone were sufficient for this gain, which supports their use where real events are hard to obtain. As a learned augmentation, they are likely preferable to simple hand-crafted transformations, although we did not test this comparison. Generated data may also bias the encoder toward paroxysmal morphology at the expense of other signal, a question our data answer only partly. No broad cost is apparent, as the 21-task aggregate is unchanged (0.531 against 0.533). Performance decreased on mental arithmetic  (balanced accuracy $-0.025$, $P=0.016$; AUROC $-0.051$, $P=0.007$) and depression ($-0.010$, $P=0.06$), consistent with capacity shifting away from stationary spectral content (Supplement~S12). We also do not yet know whether this bias causes false alarms, because we did not measure sensitivity, specificity or false-alarm rates on continuous recordings. These are needed before the model could be used for detection, and characterizing this trade-off is the next step.
\par
This study has several limitations. Pretraining drew on a single center and a clinically homogeneous population, largely patients with suspected or established epilepsy, its differential diagnoses such as dissociative seizures, syncope and transient ischemic attacks, and sleep disorders, although the cohort spans a wide range of ages and several ethnicities and was recorded over many years with several acquisition systems. Although all public evaluations were out of distribution, future corpora should extend to further sites and clinical indications. The six-region standardization averages electrodes within regions, and for four of the six channels across both hemispheres. The model therefore retains regional and temporal structure, including the temporal lateralization that carries much of the localizing information in focal epilepsy, but not the fine spatial detail of a full montage on which clinical reading conventionally relies: hemispheric asymmetries outside the temporal regions and phase reversals between adjacent contacts are not visible, montage-specific re-referencing is not possible, and source localization is weakened. This standardization likely also contributes to the low identity leakage we report. On the internal benchmark it also constrains the comparators, which received regional averages in place of the single electrodes they were trained on, so their scores are best read as lower bounds.
Because each channel is placed by a continuous function of its 3D scalp position, the model requires monopolar recordings referenced to a common point. Bipolar derivations and channels referenced off the scalp have no single position, and we did not evaluate them. This matters in practice, as much clinical EEG is read in longitudinal bipolar montages. Encoding a channel as an electrode pair or using approximate positions, as REVE’s reported transfer to bipolar montages suggests~\cite{elouahidi2025}, could extend our model to such recordings. Nevertheless, within monopolar recordings, our model accepts any electrode set and retains most of its accuracy down to one electrode, suiting wearable and ambulatory devices with few monopolar electrodes. 
The contrastive objective couples only anterior and posterior electrode groups, and other pairings, such as inter-hemispheric views relevant to lateralized pathology, remain to be explored. All models were evaluated at a common analysis window, whereas the comparators were developed at model-specific window lengths, which may place some away from their intended operating point and per-model window matching would extend the benchmark. Finally, oversampling the real source events reproduced the seizure gain, which thus reflects prevalence rather than diversity. That generated data outperformed oversampling on events and schizophrenia (Supplement~S12) suggests a contribution from diversity, but remains tentative with only three runs per arm.

\par
Clinically, a frozen encoder of this kind could serve as a pre-read aid where reader time is scarce. Its tolerance of reduced electrode sets and lower identity leakage than for competing models make it a candidate for resource-limited settings with incomplete montages, subject to the monopolar requirement. Realizing this requires moving from benchmark segments to the continuous recordings clinicians actually encounter, at a clinically acceptable false-alarm rate. We release the model weights, evaluation framework and preprocessing tools to support independent verification, and see multi-site pretraining and prospective clinical evaluation as the natural next steps.

\section{Conclusion}
A generic hierarchical vision transformer, pretrained on approximately 250,000 recording-hours from a single center, matches or exceeds EEG foundation models with purpose-designed architectures, including models trained on data pooled from many institutions, while accepting any monopolar electrode set and carrying markedly less patient identity than the strongest comparator. Adding 50,000 hours of generated paroxysmal EEG improves discrimination of the rare events that carry the most diagnostic weight, as much as oversampling the real events from which it was generated, at no measurable cost to overall performance. Both results were obtained with a frozen encoder on public tasks entirely out of distribution, so they reflect the learned representation rather than task-specific tuning. Within epileptology, the representation is a plausible basis for epilepsy diagnosis, syndrome classification and seizure annotation, and beyond it for prognosis in neurodegenerative disease.
\par
The recordings behind this model were not gathered for research but accumulated over 22 years of routine clinical care at one center. Many epilepsy centers hold similar archives, and this study shows what one such archive can support on its own, without pooling across institutions and without labels.

\section{Figures}\label{figures}

\clearpage
\section{Tables}

\begin{table}[H]
\centering
\footnotesize
\caption{The strongest open EEG foundation models; pretraining hours are wall-clock recording hours. * EEGPT is described in its abstract as a model of more than 10 million parameters; the variant used for all of its reported downstream results is the large configuration at 101M parameters, which includes the predictor and reconstructor used only during pretraining. The paper gives no encoder-only count. $\dagger$ CBraMod pretrains on a filtered subset of the Temple University Hospital archive totaling more than 9,000 hours; the frequently quoted figure of 14,987 subjects describes the full archive before filtering rather than the retained subset. $\ddagger$ The BIOT paper does not state a parameter count; 3.2M is the figure reported for it in later comparisons.}
\label{tab:table1}
\begin{tabular}{@{}L{2.1cm}L{1.2cm}L{1.3cm}L{1.1cm}L{2.9cm}L{2.9cm}L{1.5cm}@{}}
\toprule
Model & Venue & Pretraining hours & Subjects & Backbone & Self-supervised objective & Parameters \\
\midrule
BIOT~\cite{yang2023} & NeurIPS 2023 & not reported & not reported & Linear Transformer over spectrogram tokens & signal perturbation with contrastive matching & 3.2M$\ddagger$ \\
\rowrule
LaBraM~\cite{jiang2024} & ICLR 2024 & $\sim$2,500 & not reported & Transformer, masked token prediction & masked prediction of discrete codebook tokens & 5.8M to 369M \\
\rowrule
EEGPT~\cite{wang2024} & NeurIPS 2024 & not reported & 279 & Transformer with momentum target encoder & latent alignment + masked reconstruction & 101M* \\
\rowrule
CBraMod~\cite{wang2025} & ICLR 2025 & $>$9,000 & not reported$\dagger$ & Criss-cross Transformer & masked reconstruction & 4.0M \\
\rowrule
REVE~\cite{elouahidi2025} & NeurIPS 2025 & 61,415 & 24,274 & Masked autoencoder with 4D positional encoding & masked block reconstruction + global-token auxiliary & 12M to 408M \\
\rowrule
EPI-250K / EPI-300K (this work) & -- & 251,000 & 8,352 & Hierarchical Transformer & joint-embedding latent prediction + contrastive auxiliary + SIGReg regularizer & 112M \\
\bottomrule
\end{tabular}
\end{table}

\begin{table}[H]
\centering
\footnotesize
\caption{Model performance on public benchmarks and on held-out clinical recordings. Cells are balanced accuracy / AUROC. Upper block: the nine clinical tasks of the 21-task public benchmark, all models run through an identical frozen-probe pipeline with patient-grouped cross-validation. Lower block: nine tasks defined from routine clinical annotations at our own center, 2,939 patients, all held out from pretraining. Our arms are means over three pretraining runs each (run-to-run standard deviation of the aggregate 0.0010 for EPI-250K and 0.0013 for EPI-300K); comparators are their single released checkpoints. All 21 tasks with run-to-run standard deviations are given in Supplement Table~S14.1. Bold marks the best value of each metric in each row. BENDR, EEG-DINO and NeuroLM require a fixed 19-channel montage and could not be run on either evaluation in full, so they are not listed.}
\label{tab:table2}
\fittable{%
\begin{tabular}{@{}lccccccc@{}}
\toprule
Task & EPI-250K & EPI-300K & REVE & BIOT & EEGPT & LaBraM & CBraMod \\
\midrule
\multicolumn{8}{@{}l}{\textit{Public benchmark (21 tasks)}} \\
seizure (tusz) & 0.614 / .659 & 0.652 / \textbf{.712} & 0.627 / .682 & 0.601 / .643 & 0.594 / .636 & \textbf{0.658} / .711 & 0.646 / .700 \\
\rowrule
events (tuev) & 0.577 / .883 & \textbf{0.597 / .887} & 0.583 / .878 & 0.485 / .829 & 0.474 / .798 & 0.496 / .836 & 0.469 / .816 \\
\rowrule
slowing (tusl) & 0.785 / .878 & 0.796 / .886 & 0.832 / .934 & 0.734 / .824 & 0.797 / .866 & 0.797 / .877 & \textbf{0.837 / .940} \\
\rowrule
artifact (tuar) & \textbf{0.672} / .835 & 0.663 / .831 & 0.583 / \textbf{.844} & 0.545 / .776 & 0.507 / .748 & 0.526 / .772 & 0.518 / .788 \\
\rowrule
abnormal (tuab) & 0.747 / .816 & 0.743 / .814 & \textbf{0.763 / .836} & 0.741 / .817 & 0.717 / .787 & 0.706 / .784 & 0.733 / .812 \\
\rowrule
parkinsons & 0.691 / .792 & \textbf{0.693 / .802} & 0.618 / .694 & 0.668 / .772 & 0.650 / .735 & 0.654 / .753 & 0.593 / .698 \\
\rowrule
schizophrenia & 0.613 / .677 & \textbf{0.620 / .681} & 0.611 / .663 & 0.599 / .657 & 0.613 / .670 & 0.576 / .620 & 0.524 / .544 \\
\rowrule
depression & 0.864 / \textbf{.942} & 0.854 / .938 & \textbf{0.871} / .940 & 0.869 / .939 & 0.858 / .938 & 0.848 / .924 & 0.845 / .924 \\
\rowrule
dementia & 0.464 / .633 & \textbf{0.480} / .653 & 0.476 / \textbf{.660} & 0.479 / .642 & 0.462 / .635 & 0.429 / .609 & 0.394 / .554 \\
\rowrule
\textbf{mean of 21 tasks} & 0.5312 & \textbf{0.5333} & 0.5276 & 0.4980 & 0.5180 & 0.5135 & 0.4907 \\
\midrule
\multicolumn{8}{@{}l}{\textit{Held-out internal benchmark (9 tasks)}} \\
sleep stage (5-class) & 0.798 / .955 & \textbf{0.801 / .957} & 0.757 / .941 & 0.801 / .953 & 0.730 / .930 & 0.779 / .949 & 0.763 / .943 \\
\rowrule
seizure vs wake & 0.895 / .972 & \textbf{0.901 / .974} & 0.873 / .964 & 0.887 / .970 & 0.878 / .969 & 0.864 / .968 & 0.872 / .966 \\
\rowrule
seizure vs sleep & 0.842 / .921 & \textbf{0.846 / .924} & 0.822 / .899 & 0.834 / .912 & 0.801 / .879 & 0.821 / .905 & 0.822 / .898 \\
\rowrule
seizure vs spike & 0.755 / .833 & \textbf{0.768 / .847} & 0.734 / .801 & 0.748 / .825 & 0.694 / .757 & 0.736 / .808 & 0.736 / .802 \\
\rowrule
spike vs wake & 0.950 / .990 & \textbf{0.954 / .992} & 0.933 / .989 & 0.938 / .986 & 0.936 / .987 & 0.942 / .990 & 0.939 / .988 \\
\rowrule
artifact vs wake & 0.881 / .974 & \textbf{0.889 / .975} & 0.838 / .966 & 0.867 / .969 & 0.834 / .967 & 0.811 / .965 & 0.857 / .970 \\
\rowrule
seizure vs artifact & 0.721 / .795 & \textbf{0.728 / .800} & 0.685 / .755 & 0.692 / .763 & 0.646 / .713 & 0.702 / .770 & 0.687 / .750 \\
\rowrule
artifact type (8-class) & 0.290 / .690 & \textbf{0.303 / .698} & 0.275 / .676 & 0.295 / .690 & 0.259 / .667 & 0.294 / .694 & 0.287 / .688 \\
\rowrule
clinical event type (7-class) & 0.336 / .778 & \textbf{0.342 / .785} & 0.312 / .742 & 0.311 / .764 & 0.269 / .718 & 0.313 / .775 & 0.290 / .760 \\
\rowrule
\textbf{mean of 9 tasks} & 0.719 / .879 & \textbf{0.726 / .884} & 0.692 / .859 & 0.708 / .870 & 0.672 / .843 & 0.696 / .869 & 0.695 / .863 \\
\bottomrule
\end{tabular}}
\end{table}

\section*{Acknowledgements}
We thank Pau Vilimelis Aceituno for critically reading the manuscript before submission. This work was made possible by a compute grant from the national Swiss AI Initiative (project A0155), by the Swiss National Science Foundation grant (SNF 197766, awarded to L.I.) and by the research grants from the Swiss Epilepsy Foundation. We thank the clinical and technical staff of the Swiss Epilepsy Center (Klinik Lengg, Zurich) for maintaining the recording archive and the Swiss National Supercomputing Center (CSCS) for compute access.

\section*{Use of AI-assisted technologies}
The authors used Claude (Anthropic) to edit text for clarity and length, check consistency between text, tables and references, draft figure sketches, and assist with parts of the preprocessing, training and evaluation code. The authors reviewed all output, tested all code and take full responsibility for the content.

\section*{Competing interests}
The authors declare no competing financial interests.

\section*{Ethics}
Retrospective research use of pseudonymized clinical recordings was approved by the cantonal ethics committee of Zurich (KEK-ZH-2019-00890) and conducted in accordance with the Declaration of Helsinki. The requirement for individual informed consent was waived for retrospective use of pseudonymized records.

\section*{Data availability}
The clinical recordings used for pretraining and for the internal benchmark, and the synthetic data derived from them, cannot be shared under the terms of the ethics approval (KEK-ZH-2019-00890). The public benchmark datasets are available from their original sources (Supplement~S14).

\section*{Code availability}
The preprocessing tools and evaluation framework are available at \url{https://github.com/Swiss-Epilepsy-Center/epi-300k/} under the Apache License 2.0. The optimized training kernels are available as Python package \url{https://pypi.org/project/hiera-optim/} under the MIT License. The weights are available at \url{https://huggingface.co/SwissEpilepsyCenter/} under the EPI Non-Commercial Research License v1.0, which permits non-commercial research use only and prohibits clinical use. The codec and generator weights are not released due to being trained on a restricted corpus. 

\section*{Author contributions}
\begin{outline}
\1 \textbf{Conceptualization:} M.K., L.I., T.D.
\1 \textbf{Methodology and software:} M.K., M.T.
\1 \textbf{Data curation and clinical annotation:} D.L., K.K., L.I., M.C.
\1 \textbf{Formal analysis and investigation:} M.K., M.T., L.I., T.D.
\1 \textbf{Clinical interpretation:} L.I., D.L., K.K., T.D.
\1 \textbf{Supervision:} M.F.Y., L.I., T.D.
\1 \textbf{Writing, original draft:} M.K., T.D.
\1 \textbf{Writing, review and editing:} all authors.
\end{outline}
L.I. and T.D. contributed equally as senior authors.

\clearpage
\section*{Supplementary Information}\label{suppinfo}
\setcounter{table}{0}\renewcommand{\thetable}{S\arabic{table}}
\setcounter{figure}{0}\renewcommand{\thefigure}{S\arabic{figure}}

This supplement holds the material needed to reproduce and to check the main text: the full configuration of every model we trained, the construction and evaluation of the synthetic corpus, the comparator setup, and the analyses that the main text states in one line. It is organized to follow the order of the main text, and each section is self-contained. Where an analysis did not work, or where a number is weaker than it first appears, that is recorded here rather than omitted.

\subsection*{S1. Model configuration}\label{sec:s1}

\textbf{Table S1.1.} Configuration of the released models. Every value below is fixed in the released configuration; none is supplied by an environment variable or overridden at launch, so the table is the single source of truth for what was trained.\\[2pt]
{\footnotesize
\begin{longtable}{@{}L{0.12\linewidth}L{0.23\linewidth}L{0.58\linewidth}@{}}
\toprule
group & parameter & value \\
\midrule
\endfirsthead
\toprule
group & parameter & value \\
\midrule
\endhead
data & loader & sharded archives from four sources (video-EEG, routine outpatient, long-term monitoring, intracranial) \\
\rowrule
data & sampling rate & 250 Hz \\
\rowrule
data & window & 7,500 samples (30 s) \\
\rowrule
data & encoder grid & 8,000 samples (32 s) = 64 patches = 8 mask units of 8 \\
\rowrule
data & crop durations & 1,250 / 3,750 / 7,500 samples (5 / 15 / 30 s) \\
\rowrule
data & channels & 8 stored (6 cortical regions, ocular, cardiac); the encoder uses the 6 cortical channels \\
\rowrule
data & shuffle buffer & 2,000 \\
\rowrule
data & workers & 16 \\
\rowrule
model & input & raw 1-D signal at its native length (no resampling to a fixed length) \\
\rowrule
model & normalization & per-sample z-score \\
\rowrule
model & patch length & 125 samples (0.5 s) \\
\rowrule
model & pooling stages & 2 \\
\rowrule
model & mask unit & 8 patches (4 s) \\
\rowrule
model & positional encoding & continuous scalp coordinates, 4 Fourier frequencies, channel identity enabled \\
\rowrule
model & predictor & 6 layers, 384 d, 12 heads \\
\rowrule
model & compilation & compiled with CUDA-graph capture, using the graph-safe masking described in S3 \\
\rowrule
objective & targets per step & 2 of 8 mask units (25\%), drawn at random \\ 
\rowrule 
objective & context & the remaining 6 mask units \\
\rowrule
objective & EMA momentum & 0.996 to 1.0, sample-tied at batch 2,048 \\
\rowrule
objective & anti-collapse & SIGReg, de-standardized, 256 projections \\
\rowrule
objective & anti-collapse weight & 0.3 (clinical); 1 (aggregate variant) \\
\rowrule
objective & contrastive & weight 1.0, fixed anterior/posterior views, online target \\
\rowrule
optimizer & type & Muon on 2-D parameters, AdamW on 1-D parameters and embeddings \\
\rowrule
optimizer & Muon LR & 4.5e-4 \\
\rowrule
optimizer & AdamW LR & 3e-4 \\
\rowrule
optimizer & width transfer & update RMS matched to AdamW (muP) \\
\rowrule
optimizer & weight decay & 0.01 \\
\rowrule
optimizer & betas & 0.9, 0.95 \\
\rowrule
schedule & warmup & 5\% of steps \\
\rowrule
schedule & final decay & on, ratio 0.1 \\
\rowrule
training & steps & 200,000 \\
\rowrule
training & batch & 512 per device, 4 devices (global 2,048) \\
\rowrule
training & precision & bf16-mixed \\
\rowrule
training & seeds & 1, 2, 3 (three reported runs) \\
\bottomrule
\end{longtable}} The pretraining loss is \begin{equation} \mathcal{L} = \mathcal{L}_{\text{pred}} + \mathcal{L}_{\text{aux}} + 0.3\,\mathcal{L}_{\text{reg}}, \end{equation} where $\mathcal{L}_{\text{pred}}$ is the smooth-L1 joint-embedding prediction loss against the EMA encoder, $\mathcal{L}_{\text{aux}}$ the InfoNCE contrastive loss between anterior and posterior views (temperature 0.1), and $\mathcal{L}_{\text{reg}}$ the SIGReg regularizer.  

No augmentation beyond the random crop. Crops are never resampled. The encoder input of 8,000 samples (32 s) is the smallest whole number of mask units (8 units of 8 patches of 125 samples) that covers a 30-second window; shorter inputs are zero-padded at the end and longer ones are centre-cropped, so the frequency content is never warped. A 30-second crop is therefore padded by 2 s and a 5-second crop by 27 s. Padding is not excluded from the pretraining objective in the released models (S16).

\subsection*{S1b. Per-stage contribution}\label{sec:s1b}
Tokens are merged at the first two stage boundaries only, so a token covers 0.5, 1.0, 2.0 and 2.0 seconds across the four stages while the width doubles from 96 to 768. Because the stages therefore differ in what they can represent, we asked which of them the downstream probe actually uses. Each stage was mean-pooled on its own and read out separately, using EPI-300K over three pretraining runs and five probe seeds with subject-grouped cross-validation.

The column marked default is the readout used for every other result in this paper: the mean-pooled final stage, 768 dimensions. The column marked multi is the concatenation of all four stages, 1,440 dimensions, which is reported here as an alternative and is not what Table 2 uses. Stage 2 or stage 3 is the strongest single stage on almost every task. The concatenation is worth noting because it is better than the default readout on the aggregate, 0.5395 against 0.5326, and better still on the sixteen non-clinical tasks, while being worse on the five Temple clinical tasks, 0.6732 against 0.6873. Since those tasks are central to this paper, the default readout is what we report.

\begin{center}
\footnotesize
\fittable{%
\begin{tabular}{@{}lrrrrrrrr@{}}
\toprule
task & classes & chance & stage 0 & stage 1 & stage 2 & stage 3 & default & multi \\
\midrule
seizure (tusz) & 2 & 0.500 & 0.609 & 0.607 & 0.635 & \textbf{0.654} & 0.652 & 0.627 \\
\rowrule
events (tuev) & 6 & 0.167 & 0.459 & 0.563 & \textbf{0.611} & 0.593 & 0.597 & 0.607 \\
\rowrule
slowing (tusl) & 2 & 0.500 & 0.712 & 0.769 & 0.785 & \textbf{0.786} & 0.781 & 0.777 \\
\rowrule
artifact (tuar) & 3 & 0.333 & 0.585 & 0.603 & 0.648 & \textbf{0.663} & 0.663 & 0.627 \\
\rowrule
abnormal (tuab) & 2 & 0.500 & 0.726 & 0.739 & \textbf{0.746} & 0.744 & 0.743 & 0.727 \\
\rowrule
parkinsons & 2 & 0.500 & 0.643 & 0.684 & 0.692 & \textbf{0.693} & 0.693 & 0.696 \\
\rowrule
schizophrenia & 2 & 0.500 & 0.564 & 0.616 & \textbf{0.642} & 0.619 & 0.620 & 0.641 \\
\rowrule
depression & 2 & 0.500 & 0.866 & \textbf{0.871} & 0.861 & 0.854 & 0.854 & 0.851 \\
\rowrule
dementia & 3 & 0.333 & 0.450 & 0.465 & \textbf{0.485} & 0.480 & 0.480 & 0.494 \\
\rowrule
mental\_arith & 2 & 0.500 & 0.578 & 0.637 & \textbf{0.664} & 0.654 & 0.655 & 0.661 \\
\rowrule
mental\_workload & 3 & 0.333 & 0.487 & 0.535 & \textbf{0.555} & 0.543 & 0.543 & 0.547 \\
\rowrule
n170 & 2 & 0.500 & 0.505 & 0.538 & \textbf{0.583} & 0.574 & 0.574 & 0.595 \\
\rowrule
n400 & 2 & 0.500 & 0.581 & 0.612 & \textbf{0.623} & 0.613 & 0.616 & 0.612 \\
\rowrule
n2pc & 2 & 0.500 & 0.518 & 0.521 & \textbf{0.535} & 0.532 & 0.530 & 0.528 \\
\rowrule
lrp & 2 & 0.500 & 0.543 & 0.558 & 0.577 & \textbf{0.583} & 0.581 & 0.582 \\
\rowrule
p3 & 2 & 0.500 & 0.500 & 0.502 & 0.504 & \textbf{0.505} & 0.505 & 0.519 \\
\rowrule
mmn & 2 & 0.500 & 0.500 & 0.501 & \textbf{0.505} & 0.501 & 0.501 & 0.510 \\
\rowrule
cvep & 20 & 0.050 & 0.115 & 0.141 & \textbf{0.188} & 0.186 & 0.187 & 0.260 \\
\rowrule
ssvep & 40 & 0.025 & 0.097 & \textbf{0.107} & 0.091 & 0.083 & 0.082 & 0.118 \\
\rowrule
motor\_exec & 16 & 0.063 & 0.086 & 0.113 & \textbf{0.124} & 0.114 & 0.115 & 0.128 \\
\rowrule
mental\_imagery & 5 & 0.200 & 0.214 & 0.209 & \textbf{0.216} & 0.213 & 0.213 & 0.220 \\
\midrule
\textbf{avg-21 bAcc} & -- & \textbf{0.381} & 0.4923 & 0.5185 & \textbf{0.5368} & 0.5327 & 0.5326 & 0.5395 \\
\midrule
\textbf{avg-21 AUROC} & -- & \textbf{0.500} & 0.6615 & 0.6904 & \textbf{0.7095} & 0.7037 & 0.7042 & 0.7082 \\
\midrule
\textbf{avg 5 clinical} & -- & \textbf{0.400} & 0.6183 & 0.6562 & 0.6852 & \textbf{0.6878} & 0.6873 & 0.6732 \\
\midrule
\textbf{avg 16 other} & -- & \textbf{0.375} & 0.4529 & 0.4755 & \textbf{0.4904} & 0.4842 & 0.4843 & 0.4977 \\
\bottomrule
\end{tabular}}
\end{center}
Values in this table were computed before the background-slowing task was resampled to 250 Hz (Supplement S12); with that correction the default readout scores 0.796 on slowing and 0.5333 on the 21-task mean, as in the main text. The chance column is the balanced-accuracy floor of a uniform random classifier, one divided by the number of classes; it is the reference against which each entry should be read, since the 21 tasks range from two to forty classes and a raw mean over them mixes floors of 0.500 and 0.025. Run-to-run standard deviation on the aggregate is 0.0005 to 0.0025 depending on the column.

\subsection*{S2. Positional encoding}\label{sec:s2}
The encoding of a scalp position $p$ is $\mathrm{LayerNorm}\!\left(\mathrm{Fourier}_{3}(p) + \mathrm{MLP}(p)\right)$, with the same constants as REVE: margin 0.4, width $1 + 2 \times 0.4$, frequency scaling $2\pi f / \text{width}$, sine and cosine terms concatenated, and an MLP branch of a bias-free linear layer, a GELU nonlinearity and a layer normalization. The two branches are summed then normalized, not applied sequentially.

\textbf{Coordinates supplied during training.} The encoding module itself is a deterministic function of the coordinate it is given. The randomization happens upstream, in what coordinate is supplied. Each of the six scalp inputs is a regional average of several electrodes, and there is no single position that is the correct one for such an average. During training we therefore draw the position of a uniformly random member electrode of that region and add Gaussian jitter, so that across the corpus the model sees a region described by a spread of plausible positions instead of one arbitrary point. At inference the region centroid is used, which is the mean of the positions seen in training. This varies the position label attached to a fixed regional average; it does not give the model access to the individual electrodes, which were averaged before the data reached it.

\begin{center}
\footnotesize
\begin{tabularx}{\linewidth}{@{}lX@{}}
\toprule
phase & coordinate supplied to the encoding \\
\midrule
training & a uniformly random member electrode of that region, plus Gaussian jitter, SD 0.03 (normalized units) \\
\rowrule
inference & region centroid \\
\bottomrule
\end{tabularx}
\end{center}

\textbf{Differences from REVE.}

\begin{center}
\footnotesize
\begin{tabularx}{\linewidth}{@{}lXX@{}}
\toprule
aspect & REVE & this work \\
\midrule
spatial axes & 4 (channel x time-patch) & 3 (temporal axis redundant under per-channel encoding) \\
\rowrule
electrode resolution & coordinates looked up by electrode name in a 543-entry bank, then encoded continuously & coordinates supplied directly, then encoded continuously \\
\rowrule
coordinate noise & noise ratio 0.0025 & member sampling plus jitter of 0.03 \\
\rowrule
crop logic & a special case for one embedding width & a general slice for any width \\
\bottomrule
\end{tabularx}
\end{center}

\textbf{Verification.} The REVE baseline we compare against was reproduced from the released weights and is bit-identical to it: all 140 tensors load, none are missing or unexpected, and the maximum absolute difference between our embeddings and the released model's on identical input is zero to three decimal places. Our own encoding is an adaptation of the same formulation rather than a reimplementation of it, and we do not claim numerical equivalence for it. Two alternative encodings were implemented and not adopted, random Fourier features at a lengthscale of 0.4 and real spherical harmonics to degree 4; their downstream results are in S16, where all three sit within about 0.01 of each other.

\subsection*{S3. Optimized kernels}\label{sec:s3}
The optimized backbone is released as an open-source package under the MIT Licence. It is numerically equivalent to the reference implementation: training loss agrees to within 5e-3 in bf16, the worst gradient RMS difference is 4.4e-5, and the graph-safe one-dimensional loss is bit-identical for a matched mask.

Two changes: (i) 4-D attention reshape so scaled dot-product attention dispatches to a fused backend instead of the math fallback; (ii) a gather and scatter rewrite of boolean mask indexing, removing the data-dependent shape and permitting the whole step to be captured as a single CUDA graph.

\textbf{Table S3.1.} GH200, 8 input channels, batch 128, forward + backward, bf16.\\[2pt]
\begin{center}
\footnotesize
\begin{tabularx}{\linewidth}{@{}lllX@{}}
\toprule
variant & eager & layout only & graph-safe + compile \\
\midrule
Hiera-Tiny & 1.00x & 1.75x & 2.20x \\
\rowrule
Hiera-Small & 1.00x & 1.46x & 2.34x \\
\rowrule
Hiera-Base & 1.00x & 1.32x & \textbf{2.37x} (112.2 to 47.3 ms; 1,141 to 2,705 samples/s) \\
\rowrule
Hiera-Large (b64) & 1.00x & 1.40x & 2.72x (140 to 52 ms) \\
\rowrule
Hiera-Large (b128) & 1.00x & 1.47x & 1.73x (169 to 98 ms) \\
\bottomrule
\end{tabularx}
\end{center}
\textbf{Table S3.2.} The 1-D per-channel model used in this work, GH200, Hiera-Base.\\[2pt]
\begin{center}
\footnotesize
\fittable{%
\begin{tabular}{@{}lrrr@{}}
\toprule
batch & eager & layout only & graph-safe + compile \\
\midrule
128 & 1,931 samples/s & 0.92x (no effect) & \textbf{8.46x} (16,333 samples/s) \\
\rowrule
512 & 7,643 samples/s & 1.22x & 3.12x (23,829 samples/s) \\
\bottomrule
\end{tabular}}
\end{center}
The two changes help different models for different reasons. The two-dimensional model spends its time inside attention, so dispatching attention to a fused kernel is what helps it. The one-dimensional per-channel model used in this paper is limited by the number of separate operations launched on the accelerator rather than by the arithmetic in any of them, since each channel is encoded on its own; the layout fix therefore does nothing for it, and the entire eightfold gain comes from capturing the step as a single graph, which is possible only once the mask indexing no longer produces a data-dependent shape. Graph capture also reduces peak memory 3.5-fold at batch 512, from 3.5 GB to 1.0 GB.

\subsection*{S4. Training configuration and compute}\label{sec:s4}

\textbf{Throughput.}

\begin{center}
\footnotesize
\fittable{%
\begin{tabular}{@{}lrr@{}}
\toprule
component & throughput & note \\
\midrule
foundation model, per-channel, batch 512 & \textasciitilde 1,546 windows/s/GPU & MFU \textasciitilde 19\%, launch-bound \\
\rowrule
optimized-kernel 2-D model & \textasciitilde 6,700 samples/s on 4 GPUs &  \\
\rowrule
codec & \textasciitilde 534 samples/s & bandwidth-bound, MFU 1-2\% by design \\
\rowrule
flow generator & \textasciitilde 9.6 samples/s/GPU & compiled \\
\bottomrule
\end{tabular}}
\end{center}
The foundation model reaches only about 19 percent of the accelerator's peak arithmetic rate. Encoding each channel separately means the step is composed of many small operations, and its speed is set by how fast they can be launched rather than by how fast they compute. The codec is similarly far from peak because it is limited by memory bandwidth.

\subsection*{S5. Model size}\label{sec:s5}
We trained a base and a large configuration at matched compute and found their downstream performance equivalent. We report this as saturation with respect to the volume of data available from a single site, and not as a scaling law: two points at one compute budget cannot establish the shape of a curve, and the comparison holds the corpus fixed, so it says nothing about what a larger corpus would support. Width transfer under maximal-update parameterization was validated across the size change, so the larger model was not simply mistuned.

A five-point scaling-law family, and a patient-disjoint re-run of it, were conducted earlier over spectrogram inputs. They are not reported here because the input representation was subsequently replaced by raw waveforms, which makes those results incomparable to everything else in this paper.

\subsection*{S6. EEG codec}\label{sec:s6}
Generating EEG directly in the time domain is expensive: one 30-second window of eight channels at 250 Hz is 60,000 numbers, and a generative model that has to produce every one of them spends most of its capacity on the sample-to-sample continuity of the waveform rather than on its clinical morphology. We therefore train a codec first, an autoencoder whose only job is to compress the waveform into a much smaller latent sequence that can be decoded back to a signal, and then train the generative model in that latent space. The generator described in S7 never sees a raw waveform.

The codec is a variational autoencoder in the style of the neural audio codecs DAC and EnCodec, adapted to EEG. It is built from weight-normalized convolutions with snake activations, which are periodic and hold up better than rectified units on oscillatory signals, and residual units at dilations of 1, 3 and 9, so that a single layer stack sees both fast transients and slower rhythms. Downsampling and upsampling are strided rather than pooled. Each channel passes through the codec on its own, with the weights shared across channels, so the codec learns what an EEG channel looks like rather than what a particular montage looks like, and it is indifferent to how many channels a recording has. Cross-channel structure is left entirely to the generator, which sees all eight latent streams jointly.

The bottleneck is continuous, regularized by a small Kullback-Leibler term, rather than discrete as in the residual vector quantization or finite scalar quantization schemes that are more common in audio. Two considerations drove that choice. A discrete vocabulary allocates its codes in proportion to how often a pattern occurs, so the morphologies that matter clinically, which are by definition rare, are the ones a learned vocabulary is most likely to spend no codes on. And a rectified-flow generator transports one continuous distribution onto another, so a continuous latent is what it expects; putting a discrete code in its place would require either a relaxation or a separate autoregressive prior.

Because EEG contains spikes and artifacts, each channel was scaled with the median and the median absolute deviation, which are barely affected by such outliers. The deviation was multiplied by 1.4826 so that it is expressed in the same units as a standard deviation~\cite{rousseeuw1993}, and values beyond 20 of these units were clipped.

\begin{center}
\footnotesize
\begin{tabularx}{\linewidth}{@{}lX@{}}
\toprule
item & value \\
\midrule
deployed configuration & width 128, strides 4 and 5 (20x downsampling), latent dimension 4 \\
\rowrule
latent shape & (B, 8, 4, 375) per 30 s \\
\rowrule
reconstruction & \textasciitilde 13 dB SI-SDR \\
\rowrule
throughput & \textasciitilde 534 samples/s \\
\rowrule
losses & Huber (time) 1.0 + multi-resolution STFT 1.0 + KL 1e-4 \\
\rowrule
STFT term & 4 FFT sizes, log-magnitude L1 + spectral convergence + phase penalty at 0.5 within the term \\
\rowrule
training & 30 s single-channel, raw volts, robust norm (median, scaled MAD), clamp 20 robust SD \\
\rowrule
optimizer & AdamW 2e-4, cosine + warmup, grad clip 1.0, batch 64, 4x GH200 \\
\bottomrule
\end{tabularx}
\end{center}
Reconstruction quality is reported as the scale-invariant signal-to-distortion ratio, which compares the energy of the original waveform against the energy of the reconstruction error after the best global rescaling, so it is not inflated by a codec that merely gets the amplitude right. The deployed configuration reaches approximately 13 dB, meaning the residual carries roughly five percent of the signal energy.

\textbf{How much the compression costs, and how to measure it.} A 13 dB reconstruction is visibly imperfect, so the relevant question is whether what the codec discards is clinically important. Two measurements disagree: A classifier two-sample test, which trains a discriminator to tell reconstructions apart from real signal, succeeds almost completely, at 0.996 against a floor of 0.507: something about a reconstructed window is reliably detectable. Yet a seizure classifier trained entirely on reconstructions and tested on real data performs as well as one trained on real data throughout, 0.847 against 0.848, so whatever the discriminator is detecting carries no seizure information. Ablating the signal band by band localizes the whole of the discriminator's advantage above roughly 13 Hz, in the broadband and myogenic texture rather than in the rhythmic activity a reader interprets. The conclusion we draw is a methodological one: a two-sample test is a sensitive detector of any systematic difference whatever, including differences no downstream task depends on, and on its own it overstates the cost of a biosignal codec.

Two variants were tried and rejected. Adversarial codec training, standard practice in neural audio coding, gave roughly four times worse spectral error here. Low-pass filtering the decoder output, on the reasoning that the codec's errors are concentrated at high frequency, gave no measurable gain.

\subsection*{S7. Flow generator}\label{sec:s7}
The generator is a diffusion transformer trained with a rectified-flow objective, operating on the joint eight-channel latent produced by the codec. A flow model learns a velocity field that transports Gaussian noise onto the data distribution along a path indexed by an integration time; sampling means starting from noise and integrating that field. The rectified-flow formulation trains the paths to be close to straight, which matters in practice because a straight path can be integrated accurately in few steps, and here 64 Euler steps suffice where a curved path would need several hundred. The transformer itself conditions on the integration time through adaptive layer normalization, so the same weights behave differently at different points along the path, and attends jointly over channels and time, which is where the correlation structure between channels is learned. The codec is frozen throughout and encodes on the fly.

\begin{center}
\footnotesize
\begin{tabularx}{\linewidth}{@{}lX@{}}
\toprule
item & value \\
\midrule
architecture & per-channel embed, full joint channel-time attention (SDPA), RMSNorm, SwiGLU, RoPE on time, AdaLN-zero, velocity output \\
\rowrule
conditioning & unconditional \\
\rowrule
dimensions & 512 d, depth 12, 8 heads \\
\rowrule
training & batch 32, learning rate 2e-4, 250,000 steps, bf16, compiled, 4x GH200 with distributed data parallelism \\
\rowrule
codec & frozen, encodes on the fly \\
\rowrule
latent standardization & scale 1.269 \\
\rowrule
sampling & 64 Euler steps \\
\rowrule
compiled throughput & 2.1x, bit-identical; \textasciitilde 9.6 samples/s/GPU, \textasciitilde 140,000 samples/h/node \\
\bottomrule
\end{tabularx}
\end{center}
Sampling temperature has a narrow usable range. Above 1 it injects high-frequency noise, and below 1 the amplitude of the generated signal collapses, so it is left at 1. The deployed 64-step generator produces channels that are correlated with one another and a clean QRS complex on the cardiac channel, which is the simplest available check that the joint structure across channels survived. Two distillation methods were explored and neither was used: reflow reduces the number of steps but collapses the diversity of what is generated, and MeanFlow achieves single-step sampling but couples the channels too weakly.

\textbf{Known limits.} Generated windows are smoother at high frequency than real EEG. This is inherited from the codec, whose own reconstruction error sits in the same band, so it is a ceiling the generator cannot pass rather than a defect of the flow model. Three attempts to lift it did not work. A colored-noise prior matched to the spectral slope of EEG, with the noise schedule adjusted to equalize signal-to-noise ratio across frequency, did not change the outcome. A latent generative adversarial network raised the gamma-band power that was being used as a proxy for high-frequency realism, but did so by adding broadband noise rather than structure, which the two-sample test and a visual mosaic of samples both exposed; the proxy improved while the samples got worse. An exponential moving average of the weights controls the tendency of samples to be over-dispersed in amplitude, but it does so by smoothing away exactly the sharp morphology the seizure corpus needs, so it was not used.

\textbf{Evaluating generated EEG.} The customary way to assess synthetic EEG is a suite of spectral summaries: power spectral density, spectral edge frequency, band powers. On this suite a transformer-based adversarial model that produced visibly artificial traces scored above the flow model. The two measures that separated them correctly were a discriminator trained to tell real from generated windows, and a mosaic of samples inspected by eye. We report the spectral comparison in Figure 2 because it is what readers expect and because it is a necessary condition, but spectral agreement alone is not evidence that synthetic EEG is realistic, and we did not treat it as such when choosing between generators. Every candidate generator was compared with real recordings on one fixed suite: error in the mean power spectrum, per-band Wasserstein distances, mean and 95th-percentile band-power ratios (coverage of rare high-power windows), inter-channel correlation, sample diversity and mean pairwise distance, Hjorth complexity, spectral edge frequency, line length, permutation entropy, an automated signal-quality score and amplitude, together with the learned real-versus-generated discriminator, visual mosaics of samples, and train-on-synthetic, test-on-real seizure classification.  

\textbf{Edit strength.} The seizure corpus uses an edit strength of 0.5, set before generation and tested afterwards in two sweeps. A seizure classifier trained on edited windows and tested on held-out real recordings scored 0.773 to 0.778 at every edit strength from 0.2 to 0.7, so the task-relevant signal does not depend on the setting. Correlation between edited window and source event fell from 0.96 for a pure codec round trip to 0.89 at 0.25 and 0.75 at 0.5 (eight epileptiform source events, six channels), while the ratio of high-frequency (20 to 45 Hz) to low-frequency (1 to 8 Hz) power stayed at the codec's level at every setting. Higher edit strengths therefore add variation around the source event without further smoothing.

\textbf{Reaching rare events.} Unconditional sampling produces ordinary background in proportion to how ordinary it is, so obtaining rare morphologies needs a way to steer. The obvious instrument does not work: the exact log-likelihood available from the flow model is inverted with respect to clinical rarity, giving an AUROC of 0.326 for identifying rare events, because it tracks how complex a signal is rather than how unusual it is clinically, and clinically rare patterns are often simple. Self-guided minority sampling at a guidance strength of 0.5 does reach the epileptiform slow-wave tail. Sequential Monte Carlo and Feynman-Kac steering both reach it as well but collapse the diversity of what they return, which defeats the purpose of generating data.

\subsection*{S8. Synthetic corpus}\label{sec:s8}
The corpus added to pretraining for EPI-300K is 50,000 hours of EEG generated from paroxysmal events, six million windows of 30 seconds each, produced by editing real annotated paroxysmal events through the codec and generator described in S6 and S7. It is the only generated corpus on which any result in this paper depends.

\textbf{Recipe for the 50,000-hour corpus generated from paroxysmal events.}

\begin{center}
\footnotesize
\begin{tabularx}{\linewidth}{@{}lX@{}}
\toprule
parameter & value \\
\midrule
edit strength & 0.5 \\
\rowrule
sampling steps & 64 \\
\rowrule
generator and codec & the deployed 64-step generator and 20x codec \\
\rowrule
source events & 64,290 real annotated paroxysmal events \\
\rowrule
crop & central 30 s of a 120 s window (samples 11250 to 18750) \\
\rowrule
amplitude target & SD 2.816 over the six scalp channels; multiplier computed per run from a 256-sample probe \\
\rowrule
variants per source event & \textasciitilde 93 \\
\rowrule
pretraining dose & 8x nominal weight \\
\bottomrule
\end{tabularx}
\end{center}
The seizure corpus is not sampled from noise. Each window starts from a real annotated event, which is encoded, mixed with noise to a chosen strength, and then integrated back to a clean sample. The edit strength of 0.5 is both the coefficient at which the real latent is mixed with noise and the point on the interpolant from which integration begins. Integration always runs to zero, so every generated window is fully denoised and inherits the morphology of a real event while varying its expression; none of them is a partially noised intermediate. This is why the edit strength should not be read against the integration times shown along the sampling trajectory in Figure 2, which are states of a different process: that figure shows the unconditional path from noise to data, whereas the corpus used downstream starts halfway along a path that begins at a real recording.

\textbf{Composition of source events.} Source events were selected by exact match of the free-text clinical annotation against the terms seizure, Anfall, ETP and spike wave.

\begin{center}
\footnotesize
\fittable{%
\begin{tabular}{@{}lrr@{}}
\toprule
annotation type & count & class \\
\midrule
ETP (epileptiform transient) & 42,315 & interictal \\
\rowrule
spike-wave & 12,053 & interictal \\
\rowrule
seizure & \textasciitilde 12,000 & ictal \\
\rowrule
Anfall (German: seizure) & \textasciitilde 8,000 & ictal \\
\bottomrule
\end{tabular}}
\end{center}
64,290 source events drawn uniformly from this pool of \textasciitilde 74,000: approximately three quarters interictal, one quarter ictal. The exact-match filter excludes 31,536 events annotated "spike" alone. Per-type counts within the subsample were not recorded at generation time.

\subsection*{S9. Patient-identity audit}\label{sec:s10}
A representation can score well on clinical tasks while also encoding who the patient is, which matters both because patient identity is a confound that inflates any evaluation not grouped by patient, and because an identity-carrying representation is harder to share. We audit this with the diagnostics of Lin et al. (2026), run without modification on the frozen representations, using the same electrode set and the same cache as the main benchmark. The probe is trained to predict patient identity from the embedding, so a higher balanced accuracy means more identity is present. The residual reported in the final row is what remains after closed-form linear concept erasure, which removes the identity direction from the representation; it measures how much identity survives an attempt to strip it out linearly.

\textbf{Table S9.1.} Balanced accuracy of a linear probe trained to identify the patient (higher = more identity encoded). One pretraining run per model.\\[2pt]
\begin{center}
\footnotesize
\fittable{%
\begin{tabular}{@{}lrrr@{}}
\toprule
dataset & EPI-250K & EPI-300K & REVE \\
\midrule
dementia & 0.556 & 0.514 & 0.929 \\
\rowrule
depression & 0.593 & 0.658 & 0.832 \\
\rowrule
mental\_arith & 0.690 & 0.785 & 0.969 \\
\rowrule
mental\_workload & 0.535 & 0.543 & 0.913 \\
\rowrule
parkinsons & 0.591 & 0.609 & 0.918 \\
\rowrule
schizophrenia & 0.621 & 0.627 & 0.935 \\
\rowrule
tuab & 0.525 & 0.553 & 0.952 \\
\rowrule
tuar & 0.495 & 0.517 & 0.853 \\
\rowrule
tuev & 0.743 & 0.774 & 0.925 \\
\rowrule
tusl & 0.585 & 0.606 & 0.938 \\
\rowrule
tusz & 0.601 & 0.622 & 0.945 \\
\midrule
\textbf{mean (11)} & \textbf{0.594} & 0.619 & 0.919 \\
\midrule
\textbf{residual after erasure} & \textbf{0.032} & 0.046 & 0.075 \\
\bottomrule
\end{tabular}}
\end{center}

\subsection*{S10. Comparator configuration}\label{sec:s11}
\textbf{REVE.} Official unmodified weights (REVE-Base, brain-bzh release: 140 backbone tensors + (543,3) learned position bank). Official configuration: embedding 512, depth 22, 8 heads, patch 200, overlap 20, 4 frequencies, evaluation noise 0. Fed at its required 200 Hz via anti-aliased polyphase resample, using its own name-keyed position bank and attention pooling.

Because REVE is the comparator our own results are measured against most closely, we verified that our copy of it behaves identically to the released one. All 140 backbone tensors load with none missing and none unexpected, and the maximum absolute difference between our embeddings and the released model's on identical input is zero to three decimal places. The inference path was additionally audited line by line against the published source. We also confirmed that REVE's learned position bank is loaded with the correct anatomical coordinates and is actually in use, by checking that shuffling the positions changes the embedding.

Relation to published numbers: our REVE figures sit below REVE's paper (cache250 TUAB \textasciitilde 0.746 against \textasciitilde 0.81 published) because our probe is deliberately stricter, a plain logistic regression on a single pooled representation under patient-grouped CV, applied identically to every model. Reproducing REVE's own token-grid head under our folds recovers +0.013; on the official split REVE's TUAB recovers to \textasciitilde 0.781.

\textbf{Others.} BIOT, LaBraM, EEGPT, CBraMod run from released weights using their published inference code through the same adapter. BENDR, EEG-DINO and NeuroLM resolve channels by name against a fixed 19-channel monopolar montage and cannot be run on 10 of the 21 tasks, so they are not included in the reported comparison.

\subsection*{S11. Internal clinical validation}\label{sec:s11b}
\begin{center}
\footnotesize
\begin{tabularx}{\linewidth}{@{}lX@{}}
\toprule
item & value \\
\midrule
corpus & video-EEG recordings held out from pretraining, with patient identifiers \\
\rowrule
categories & 53 annotated \\
\rowrule
patients & 2,939 \\
\rowrule
window & 8 channels x 7,500 samples, 30 s at 250 Hz, raw volts \\
\rowrule
channels 0 to 5 & frontal, central, left-temporal, right-temporal, parietal, occipital regional averages \\
\rowrule
channels 6, 7 & real ocular and cardiac; not used by our encoder or by any comparator \\
\rowrule
protocol & patient-level stratified group 5-fold cross-validation, 5 folds x 5 seeds; standardization followed by logistic regression (quasi-Newton solver, inverse regularization 1.0, 2,000 iterations) \\
\rowrule
cache & a common 250 Hz cache, built once and shared across all models \\
\bottomrule
\end{tabularx}
\end{center}

\textbf{Task definitions.} Classes are routine clinical annotation categories; numbers are windows per class. Windows were sampled up to a fixed number per class (at most 20 per patient and class), so class proportions reflect this sampling, not clinical prevalence. Performance at natural seizure prevalence is reported on the official Temple split (Supplement S17).\\[2pt]
\begin{center}
\footnotesize
\begin{tabularx}{\linewidth}{@{}lXr@{}}
\toprule
task & classes (windows) & total \\
\midrule
sleep stage & N1, N2, N3, REM, wake (1,000 each) & 5,000 \\
\rowrule
seizure vs wake & seizure (5,000); wake (1,000) & 6,000 \\
\rowrule
seizure vs sleep & seizure (5,000); N1, N2, N3 and REM combined (4,000) & 9,000 \\
\rowrule
seizure vs spike & seizure (5,000); spike (5,000) & 10,000 \\
\rowrule
spike vs wake & spike (5,000); wake (1,000) & 6,000 \\
\rowrule
artifact vs wake & all eight artifact categories combined (8,000); wake (1,000) & 9,000 \\
\rowrule
seizure vs artifact & seizure (5,000); all eight artifact categories combined (8,000) & 13,000 \\
\rowrule
artifact type & artifact, EEG check, ECG, electrode, format, impedance, print, test (1,000 each) & 8,000 \\
\rowrule
clinical event type & seizure (5,000), spike (5,000), arousal (2,269), other clinical (558), myoclonus (437), hyperventilation (265), discharge (140) & 13,669 \\
\bottomrule
\end{tabularx}
\end{center}

\textbf{Per-model input conventions.} Each comparator is given the convention it documents.
\begin{center}
\footnotesize
\begin{tabularx}{\linewidth}{@{}llX@{}}
\toprule
model & normalization & provenance \\
\midrule
EPI-250K / EPI-300K & raw volts, z-scored internally & native configuration \\
\rowrule
REVE & z-score & undocumented; better of \{microvolts, z-score\} \\
\rowrule
BIOT & z-score & 95th-percentile absolute amplitude, 200 Hz (NeurIPS 2023) \\
\rowrule
EEGPT & z-score & undocumented; better of \{microvolts/100, z-score\} \\
\rowrule
LaBraM & microvolts/100 & documented by the authors, 200 Hz \\
\rowrule
CBraMod & z-score & paper specifies microvolts/100 \\
\bottomrule
\end{tabularx}
\end{center}
\textbf{Channel mapping.} External models receive the six scalp regions as their nearest standard electrode (Fz, Cz, T3, T4, Pz, O1).REVE receives each region's centroid coordinate in its own coordinate frame. The ocular and cardiac channels are present in the data but are not used by our encoder or by any comparator. Restricting our model to two of the six channels lost about 0.005.

\subsection*{S12. Three-arm ablation of pretraining data}\label{sec:s11b2}
Three pretraining runs per arm, sharing the released clinical recipe, architecture, compute budget, real corpus and every training setting; they differ only in what was added to the mixture. Base and synthetic arms are the released EPI-250K and EPI-300K; the oversampling arm exists only for this comparison. P values are independent two-sample tests (see S13 for the paired alternative). The table lists the tasks discussed in the main text and every task on which synthetic data changed more than one metric significantly. Other tasks moved by at most about 0.02, none significantly on more than one metric.

\begin{center}
\footnotesize
\fittable{%
\begin{tabular}{@{}lrrrrrr@{}}
\toprule
task & metric & base & +oversample & +synthetic & synth vs base & synth vs oversample \\
\midrule
seizure & bAcc & 0.614 & 0.649 & \textbf{0.652} & \textbf{+0.038} (P=0.005) & +0.004 (P=0.47) \\
\rowrule
seizure & AUROC & 0.659 & 0.711 & \textbf{0.712} & \textbf{+0.053} (P=0.001) & +0.002 (P=0.74) \\
\rowrule
seizure & AP & 0.651 & 0.714 & 0.709 & \textbf{+0.058} (P=0.0005) & -0.005 (P=0.38) \\
\rowrule
events & bAcc & 0.577 & 0.568 & \textbf{0.597} & +0.020 (P=0.089) & \textbf{+0.029} (P=0.031) \\
\rowrule
events & AUROC & 0.883 & 0.875 & \textbf{0.887} & +0.005 (P=0.43) & +0.012 (P=0.098) \\
\rowrule
events & AP & 0.616 & 0.604 & \textbf{0.627} & +0.012 (P=0.18) & \textbf{+0.023} (P=0.056) \\
\rowrule
schizophrenia & bAcc & 0.613 & 0.595 & \textbf{0.620} & +0.007 (P=0.41) & \textbf{+0.025} (P=0.039) \\
\rowrule
schizophrenia & AUROC & 0.677 & 0.651 & \textbf{0.681} & +0.004 (P=0.70) & \textbf{+0.030} (P=0.042) \\
\rowrule
schizophrenia & AP & 0.761 & 0.743 & \textbf{0.766} & +0.005 (P=0.48) & \textbf{+0.023} (P=0.036) \\
\rowrule
slowing & bAcc & 0.785 & \textbf{0.796} & \textbf{0.796} & +0.011 (P=0.30) & -0.000 (P=0.99) \\
\rowrule
slowing & AUROC & 0.878 & \textbf{0.894} & 0.886 & +0.008 (P=0.38) & -0.008 (P=0.44) \\
\rowrule
slowing & AP & 0.884 & \textbf{0.895} & 0.892 & +0.008 (P=0.55) & -0.004 (P=0.78) \\
\rowrule
depression & bAcc & \textbf{0.864} & 0.864 & 0.854 & -0.010 (P=0.059) & -0.010 (P=0.073) \\
\rowrule
depression & AUROC & 0.942 & \textbf{0.944} & 0.938 & -0.004 (P=0.31) & -0.006 (P=0.12) \\
\rowrule
depression & AP & 0.933 & \textbf{0.935} & 0.927 & -0.005 (P=0.41) & -0.008 (P=0.21) \\ 
\rowrule mental arithmetic & bAcc & \textbf{0.680} & 0.670 & 0.655 & \textbf{-0.025} (P=0.016) & -0.015 (P=0.13) \\ 
\rowrule mental arithmetic & AUROC & \textbf{0.782} & 0.761 & 0.731 & \textbf{-0.051} (P=0.007) & \textbf{-0.030} (P=0.033) \\ 
\rowrule mental arithmetic & AP & \textbf{0.908} & 0.900 & 0.883 & \textbf{-0.024} (P=0.016) & -0.016 (P=0.054) \\
\midrule
\textbf{avg-21} & bAcc & 0.531 & 0.531 & \textbf{0.533} & -- & -- \\
\midrule
\textbf{avg-21} & AUROC & 0.701 & 0.702 & \textbf{0.704} & -- & -- \\
\midrule
\textbf{avg-21} & AP & 0.601 & 0.603 & \textbf{0.604} & -- & -- \\
\bottomrule
\end{tabular}}
\end{center}
Run-to-run standard deviation within an arm ranges from 0.001 to 0.020 depending on the task, which is the scale against which the differences in the last two columns should be read.

Slowing is the only task cached at 256 Hz rather than 250, and our adapter did not resample it, so our model alone read it under a 2.4\% frequency warp while every comparator resampled correctly. After the fix the apparent cost of synthetic data on this task reversed sign, from -0.051 (P=0.0002) to +0.011 (P=0.30), and our absolute scores fell by \textasciitilde 0.048 on the unaugmented arm.

\subsection*{S13. Paired analysis of the same runs}\label{sec:s11c}
The same nine runs as the previous section, with the arms paired by seed index. Arm means and effect sizes are identical under both analyses; only the P values differ. Values below 0.05 are set in bold, and a difference is bolded where both tests agree in placing it below that threshold.

\begin{center}
\footnotesize
\fittable{%
\begin{tabular}{@{}lrrrrr@{}}
\toprule
comparison & task & metric & difference & P unpaired & P paired \\
\midrule
synth vs base & seizure & bAcc & \textbf{+0.038} & \textbf{0.005} & \textbf{0.0499} \\
\rowrule
synth vs base & seizure & AUROC & \textbf{+0.053} & \textbf{0.001} & \textbf{0.019} \\
\rowrule
synth vs base & seizure & AP & \textbf{+0.058} & \textbf{0.0005} & \textbf{0.018} \\
\rowrule
synth vs base & events & bAcc & +0.020 & 0.089 & \textbf{0.032} \\
\rowrule
synth vs base & events & AP & +0.012 & 0.18 & \textbf{0.004} \\
\rowrule
synth vs base & slowing & bAcc & +0.011 & 0.30 & 0.32 \\
\rowrule
synth vs base & slowing & AUROC & +0.008 & 0.38 & 0.10 \\
\rowrule
synth vs base & depression & bAcc & -0.010 & 0.059 & 0.19 \\
\rowrule
synth vs oversample & seizure & bAcc & +0.004 & 0.47 & 0.38 \\
\rowrule
synth vs oversample & events & bAcc & +0.029 & \textbf{0.031} & 0.062 \\
\rowrule
synth vs oversample & events & AUROC & +0.012 & 0.098 & 0.078 \\
\rowrule
synth vs oversample & events & AP & +0.023 & 0.057 & 0.072 \\
\rowrule
synth vs oversample & schizophrenia & bAcc & \textbf{+0.025} & \textbf{0.039} & \textbf{0.004} \\
\rowrule
synth vs oversample & schizophrenia & AUROC & \textbf{+0.030} & \textbf{0.042} & \textbf{0.019} \\
\rowrule
synth vs oversample & schizophrenia & AP & \textbf{+0.023} & \textbf{0.036} & \textbf{0.021} \\
\bottomrule
\end{tabular}}
\end{center}
The table shows the signature: pairing lowers P where per-run differences are consistent (slowing, schizophrenia) and raises it where they are not (seizure, events).

\subsection*{S14. Task selection}\label{sec:s12b}
NeuralBench-EEG v1.0 defines 36 tasks over 94 datasets. We report 21: 16 through its extraction registry (cvep, dementia, depression, lrp, mental\_arith, mental\_imagery, mental\_workload, mmn, motor\_exec, n170, n2pc, n400, p3, parkinsons, schizophrenia, ssvep) and 5 Temple conversions of our own (abnormality, six-class event, artifact, seizure, background slowing).

\begin{center}
\footnotesize
\begin{tabularx}{\linewidth}{@{}L{0.17\linewidth}XX@{}}
\toprule
reason & tasks & note \\
\midrule
substituted by our own conversion & pathology, clinical event, artifact, seizure & their seizure task draws on a non-Temple corpus (Dan2023Bids), and their pathology task is the same Temple corpus under a different extraction, so our abnormality figure is not interchangeable with a reported pathology figure \\
\rowrule
not scoreable by our probe & age, psychopathology, reaction time (regression); word, sentence (text-embedding targets) & no regression or retrieval protocol implemented \\
\rowrule
technically blocked & sentence (Zuco) & the corpus requires a manual preparation step we have not completed; this task and the sex task also use a 128-electrode geodesic net rather than the 10-20 system \\
\rowrule
montage incompatible & sleep stage, sleep arousal, seizure (theirs) & see table below \\
\rowrule
not attempted & ern, sleep arousal, motor imagery; image, speech, video, typing, emotion, audiovisual stimulus & the evaluation set was built up in stages, from 10 tasks to 18, 19 and finally 21, and was fixed at that point; these tasks were not reached before it was fixed \\
\bottomrule
\end{tabularx}
\end{center}
\textbf{Montage incompatibility.} All three tasks attempted for the extension proved unencodable.

\begin{center}
\footnotesize
\fittable{%
\begin{tabular}{@{}lrrrr@{}}
\toprule
task & dataset & channels & montage & rate \\
\midrule
sleep stage & Kemp2000Analysis (Sleep-EDF) & 2 & bipolar: Fpz-Cz, Pz-Oz & 100 Hz \\
\rowrule
sleep arousal & Ghassemi2018You (PhysioNet 2018) & 6 & mastoid-referenced: F3-M2, C4-M1 & 200 Hz \\
\rowrule
seizure & Dan2023Bids (CHB-MIT) & 18 & bipolar chains: FP1-F3, F3-C3 & 256 Hz \\
\bottomrule
\end{tabular}}
\end{center}
The coordinate encoding requires a 3-D position per channel. A bipolar derivation is a difference between two electrodes and has none; a mastoid-referenced channel is referenced off the scalp. Shared constraint in our pipeline: REVE's electrodes are resolved by name in its position bank, which holds no bipolar or mastoid-referenced derivations, and BENDR, EEG-DINO and NeuroLM need all 19 monopolar names. A monopolar estimate is recoverable from a bipolar chain only up to an additive constant per chain, so conversion is not a clean substitute.

\textbf{Aggregate ceiling.} The 21 tasks are not equally informative. Well-powered clinical tasks (the five Temple tasks, among them seizure on 145 held-out patients, and the four resting-state diagnoses) sit alongside a family capped near chance, either many-class (ssvep 40, cvep 20, motor execution 16) or high-majority ERP (p3, mmn, n170). At the reported readout, EPI-300K scores 0.082 on ssvep, 0.115 on motor execution, 0.187 on cvep, 0.505 on p3 and 0.501 on mmn, against floors of 0.025, 0.0625, 0.05 and 0.5.

\par\noindent\begin{minipage}{\linewidth}
\textbf{Table S14.1.} Balanced accuracy on all 21 tasks of the public benchmark, for the seven models of Table 2, over which the 21-task mean in the main text is computed. Our models: mean $\pm$ standard deviation over three pretraining runs; comparators: single released checkpoint. EEGPT and LaBraM cannot encode the electrodes of the cvep task (--), so their means are over the remaining 20 tasks. Bold marks the best value in each row.\\[2pt]
\begin{center}
\footnotesize
\fittable{%
\begin{tabular}{@{}lccccccc@{}}
\toprule
task & EPI-250K & EPI-300K & REVE & BIOT & EEGPT & LaBraM & CBraMod \\
\midrule
\multicolumn{8}{@{}l}{\textit{Clinical tasks (as in Table 2)}} \\
seizure (tusz) & 0.614 $\pm$ 0.009 & 0.652 $\pm$ 0.007 & 0.627 & 0.601 & 0.594 & \textbf{0.658} & 0.646 \\
\rowrule
events (tuev) & 0.577 $\pm$ 0.009 & \textbf{0.597} $\pm$ 0.012 & 0.583 & 0.485 & 0.474 & 0.496 & 0.469 \\
\rowrule
slowing (tusl) & 0.785 $\pm$ 0.003 & 0.796 $\pm$ 0.014 & 0.832 & 0.734 & 0.797 & 0.797 & \textbf{0.837} \\
\rowrule
artifact (tuar) & \textbf{0.672} $\pm$ 0.011 & 0.663 $\pm$ 0.017 & 0.583 & 0.545 & 0.507 & 0.526 & 0.518 \\
\rowrule
abnormal (tuab) & 0.747 $\pm$ 0.006 & 0.743 $\pm$ 0.007 & \textbf{0.763} & 0.741 & 0.717 & 0.706 & 0.733 \\
\rowrule
parkinsons & 0.691 $\pm$ 0.007 & \textbf{0.693} $\pm$ 0.011 & 0.618 & 0.668 & 0.650 & 0.654 & 0.593 \\
\rowrule
dementia & 0.464 $\pm$ 0.011 & \textbf{0.480} $\pm$ 0.007 & 0.476 & 0.479 & 0.462 & 0.429 & 0.394 \\
\rowrule
schizophrenia & 0.613 $\pm$ 0.006 & \textbf{0.620} $\pm$ 0.011 & 0.611 & 0.599 & 0.613 & 0.576 & 0.524 \\
\rowrule
depression & 0.864 $\pm$ 0.004 & 0.854 $\pm$ 0.005 & \textbf{0.871} & 0.869 & 0.858 & 0.848 & 0.845 \\
\midrule
\multicolumn{8}{@{}l}{\textit{Other tasks}} \\
mental\_arith & 0.680 $\pm$ 0.007 & 0.655 $\pm$ 0.002 & \textbf{0.715} & 0.633 & 0.590 & 0.594 & 0.658 \\
\rowrule
mental\_workload & 0.533 $\pm$ 0.002 & 0.543 $\pm$ 0.004 & 0.588 & 0.563 & \textbf{0.598} & 0.504 & 0.552 \\
\rowrule
mental\_imagery & 0.215 $\pm$ 0.002 & 0.213 $\pm$ 0.007 & \textbf{0.235} & 0.214 & 0.223 & 0.206 & 0.196 \\
\rowrule
motor\_exec & 0.122 $\pm$ 0.004 & 0.115 $\pm$ 0.005 & \textbf{0.165} & 0.082 & 0.097 & 0.102 & 0.087 \\
\rowrule
ssvep & 0.081 $\pm$ 0.002 & 0.082 $\pm$ 0.010 & 0.078 & \textbf{0.146} & 0.089 & 0.075 & 0.070 \\
\rowrule
cvep & \textbf{0.189} $\pm$ 0.011 & 0.187 $\pm$ 0.009 & 0.123 & 0.068 & -- & -- & 0.104 \\
\rowrule
lrp & \textbf{0.583} $\pm$ 0.006 & 0.581 $\pm$ 0.009 & 0.553 & 0.509 & 0.514 & 0.527 & 0.504 \\
\rowrule
mmn & 0.501 $\pm$ 0.002 & 0.501 $\pm$ 0.003 & \textbf{0.508} & 0.501 & 0.503 & 0.503 & 0.501 \\
\rowrule
n170 & 0.566 $\pm$ 0.013 & \textbf{0.574} $\pm$ 0.004 & 0.544 & 0.506 & 0.513 & 0.510 & 0.506 \\
\rowrule
n2pc & \textbf{0.540} $\pm$ 0.007 & 0.530 $\pm$ 0.002 & 0.519 & 0.495 & 0.513 & 0.515 & 0.513 \\
\rowrule
n400 & 0.613 $\pm$ 0.008 & \textbf{0.616} $\pm$ 0.004 & 0.587 & 0.522 & 0.544 & 0.544 & 0.555 \\
\rowrule
p3 & 0.503 $\pm$ 0.001 & \textbf{0.505} $\pm$ 0.002 & 0.502 & 0.497 & 0.503 & 0.501 & 0.500 \\
\midrule
\textbf{mean of 21 tasks} & 0.5312 $\pm$ 0.0010 & \textbf{0.5333} $\pm$ 0.0013 & 0.5276 & 0.4980 & 0.5180 & 0.5135 & 0.4907 \\
\bottomrule
\end{tabular}}
\end{center}
\end{minipage}

\subsection*{S15. Frozen-encoder applications}\label{sec:s13}
\begin{center}
\footnotesize
\begin{tabularx}{\linewidth}{@{}llX@{}}
\toprule
application & corpus & result \\
\midrule
interictal epileptiform discharge detection & 58,165 windows, 18,128 discharges, 2,559 patients & internal AUROC 0.923, bAcc 0.848 at a 10 s window; external cold transfer to the Temple event corpus, region-max AUROC 0.828 \\
\rowrule
clinical sleep staging (5-class) & 453 patients & accuracy 0.778, Cohen kappa 0.704; human inter-rater kappa 0.76 (95\% CI 0.71 to 0.81) \\
\rowrule
artifact detection & Temple artifact corpus & bAcc 0.796; applied without adaptation to annotated recordings from our own center, artifact vs epileptiform events AUROC 0.785 \\
\bottomrule
\end{tabularx}
\end{center}
For the discharge detector, the positive class comprises spike, epileptiform transient, sharp and polyspike annotations, and the negative class is activity annotated as clearly non-epileptiform; seizures and annotations marked uncertain were excluded from both. Cross-validation grouped at the patient level differs from grouping at the recording level by 0.003, so the two are interchangeable here. How the per-channel scores are combined into a window score matters more than that: pooling across regions performs better on internal data, while taking the maximum over regions transfers better to the external corpus, which is consistent with discharges being focal and the external corpus differing in montage.

For sleep staging, N1 is the class that limits the result, at an F1 of approximately 0.51. It is also the class human scorers agree on least, with an inter-rater kappa of 0.24 for N1 alone, so a substantial part of the remaining error is in the labels rather than in the model. Fine-tuning the encoder gave no improvement over leaving it frozen. As a reference point on the same data, a conventional band-power feature set with logistic regression reaches a kappa of 0.480, against 0.704 for the frozen representation.

\subsection*{S16. Ablations}\label{sec:s15}
Blocks were run at different points in the program and are \textbf{not} mutually comparable in absolute terms: baselines differ in anti-collapse weight, model scale, seed count and evaluation harness. Absolute values do not correspond to Table 2. 

\textbf{Objectives.} Baseline recipe at anti-collapse weight 20, single run, frozen probe.

\begin{center}
\footnotesize
\fittable{%
\begin{tabular}{@{}lrr@{}}
\toprule
arm & avg-21 & marginal \\
\midrule
full objective & 0.530 & -- \\
\rowrule
without contrastive & 0.479 & \textbf{+0.051} \\
\rowrule
without SIGReg & 0.523 & +0.007 \\
\rowrule
without latent prediction & 0.524 & +0.006 \\
\bottomrule
\end{tabular}}
\end{center}
Under full fine-tuning the latent-prediction contribution is unchanged (+0.004 against +0.006 frozen). A gradient-cosine probe gives cos(latent prediction, contrastive) = -0.00 $\pm$ 0.10, so the small contribution is redundancy, not destructive interference; reweighting cannot recover it. Seizure is the one task where the contrastive term hurts (-0.027).

\textbf{Contrastive view construction.} All at anti-collapse weight 0.3, otherwise matched.

\begin{center}
\footnotesize
\fittable{%
\begin{tabular}{@{}lrrrrr@{}}
\toprule
view pair & avg-21 & seizure & slowing & events & parkinsons \\
\midrule
\midrule
\textbf{anterior / posterior (adopted)} & \textbf{0.5363} & 0.664 & 0.829 & 0.610 & 0.684 \\
\rowrule
subset against full & 0.5022 & 0.626 & 0.764 & 0.521 & 0.657 \\
\rowrule
temporal split & 0.4920 & 0.614 & 0.737 & 0.466 & 0.570 \\
\rowrule
EMA teacher & 0.4876 & 0.598 & 0.707 & 0.468 & 0.565 \\
\bottomrule
\end{tabular}}
\end{center}
The property that matters is maximally distinct content, not merely disjoint views: the temporal split is disjoint but quasi-stationary and loses 0.044.

\textbf{Anti-collapse weight} (de-standardized SIGReg). Aggregate and clinical optima differ, which is why two configurations exist.

\begin{center}
\footnotesize
\fittable{%
\begin{tabular}{@{}lrrr@{}}
\toprule
weight & avg-21 & seizure & slowing \\
\midrule
0.3 (released clinical) & 0.5363 & \textbf{0.664} & \textbf{0.829} \\
\rowrule
1 & \textbf{0.5416} & 0.633 & -- \\
\rowrule
3 & 0.5396 & -- & -- \\
\bottomrule
\end{tabular}}
\end{center}
\textbf{Positional encoding.} Base model, per-electrode pooled evaluation at 5,000 steps.

\begin{center}
\footnotesize
\fittable{%
\begin{tabular}{@{}lr@{}}
\toprule
encoding & avg-21 \\
\midrule
spherical harmonics, degree <= 4 & 0.606 \\
\rowrule
Fourier + MLP, coordinate noise (adopted form) & 0.604 \\
\rowrule
learned region identifiers & 0.603 \\
\rowrule
random Fourier features, lengthscale 0.4 & 0.602 \\
\rowrule
Fourier + MLP + REVE coordinate noise & 0.597 \\
\bottomrule
\end{tabular}}
\end{center}
All five encodings sit within approximately 0.01 of one another, which is close to the run-to-run variation, so this comparison does not identify a best encoding. The continuous coordinate encoding was adopted for what it makes possible rather than for accuracy: it accepts any electrode set, including positions absent from any lookup table. Two of these results run against expectation and are worth recording. Spherical harmonics, which is the geometrically natural basis on a sphere, is nominally the best of the five. And REVE's coordinate noise, which helps in its original setting, is a net negative here, which is consistent with our channels being regional averages whose positions are already varied by the member sampling described in S2.

\newpage
\textbf{Architecture and readout.}
\begin{center}
\footnotesize
\begin{tabularx}{\linewidth}{@{}lX@{}}
\toprule
ablation & effect \\
\midrule
patch length 0.5 s vs alternatives & 0.5 s best \\
\rowrule
mu\_size 8 (4 s) vs 16 (8 s), both scales &  (tiny 0.495/0.495; base 0.522/0.520) \\
\rowrule
aggregation: mean vs concat, mean-std, moments, covariance, softpool & mean near-optimal \\
\rowrule
base vs large at matched compute & flat to negative (saturation) \\
\rowrule
native lengths vs interpolation & +0.0067 native \\
\rowrule
SincNet front end & -0.014 \\
\rowrule
padding-mask training & no downstream change; not used in the released models \\
\rowrule
length-conditioned contrastive views & no effect \\
\bottomrule
\end{tabularx}
\end{center}

\textbf{Anti-collapse family.} SIGReg beats VICReg and DINO-style distillation (the latter collapses). De-standardizing the Epps-Pulley statistic was the single beneficial change of the eight-arm audit isolation (+0.007); the worst was randomized contrastive views (-0.019).

\subsection*{S17. Secondary analyses}\label{sec:s17}
\textbf{Electrode dropout.} Each montage was reduced from its full electrode set (8 to 66 electrodes, depending on the task) to the stated number of electrodes. Retention is the 21-task mean balanced accuracy at that count divided by the 21-task mean with the full montage; tasks with no more electrodes than the stated count keep their full montage. Our models are means over three pretraining runs. REVE is its released checkpoint.

\textbf{Table S17.1.} Retention of full-montage balanced accuracy (\%), and the number of tasks on which the model scores higher than REVE with a single electrode.\\[2pt]
\begin{center}
\footnotesize
\fittable{%
\begin{tabular}{@{}lrrrrr@{}}
\toprule
model & 8 & 4 & 2 & 1 & tasks ahead of REVE at 1 \\
\midrule
EPI-250K & \textbf{98.6} & \textbf{97.4} & \textbf{96.4} & \textbf{93.0} & 17 / 21 \\
\rowrule
EPI-300K & 98.4 & 97.0 & 95.9 & 92.5 & 16 / 21 \\
\rowrule
REVE & 98.3 & 96.1 & 93.3 & 90.1 & -- \\
\bottomrule
\end{tabular}}
\end{center}

\textbf{Table S17.2.} Seizure discrimination on the official Temple test split. Our models: mean $\pm$ SD over three pretraining runs; comparators: released checkpoints.\\[2pt]
\begin{center}
\footnotesize
\fittable{%
\begin{tabular}{@{}lrrr@{}}
\toprule
model & balanced accuracy & AUROC & AUPRC \\
\midrule
EPI-300K & \textbf{0.686} $\pm$ 0.006 & \textbf{0.764} $\pm$ 0.006 & 0.191 $\pm$ 0.020 \\
\rowrule
EPI-250K & 0.678 $\pm$ 0.013 & 0.750 $\pm$ 0.008 & \textbf{0.210} $\pm$ 0.009 \\
\rowrule
REVE & 0.652 & 0.759 & 0.146 \\
\rowrule
BIOT & 0.640 & 0.695 & 0.144 \\
\rowrule
CBraMod & 0.608 & 0.717 & 0.156 \\
\rowrule
LaBraM & 0.607 & 0.678 & 0.160 \\
\rowrule
EEGPT & 0.602 & 0.653 & 0.101 \\
\bottomrule
\end{tabular}}
\end{center}

\textbf{Official Temple seizure split.} 43 held-out patients, 128.6 hours, seizure prevalence about 6\% (the chance level for AUPRC). Frozen encoder and linear probe for every model, identical pipeline.


\clearpage
\begin{thebibliography}{99}
\footnotesize
\bibitem{who2024} {World Health Organization}. Epilepsy: fact sheet. \textit{Geneva: World Health Organization}. 2024. \url{https://www.who.int/news-room/fact-sheets/detail/epilepsy}
\bibitem{kwan2000} Kwan, Patrick, Brodie, Martin J. Early identification of refractory epilepsy. \textit{New England Journal of Medicine}. 342(5):314--319. 2000. doi:10.1056/NEJM200002033420503.
\bibitem{whoatlas2017} {World Health Organization}, {World Federation of Neurology}. Atlas: country resources for neurological disorders. \textit{Geneva: World Health Organization}. 2017.
\bibitem{hill2019} Hill, Chloe E., Blank, Leah J., Thibault, Dylan, et al. Continuous EEG is associated with favorable hospitalization outcomes for critically ill patients. \textit{Neurology}. 92(1):e9--e18. 2019. doi:10.1212/WNL.0000000000006689.
\bibitem{moura2014} Moura, Lidia M. V. R., Shafi, Mouhsin M., Ng, Marcus, et al. Spectrogram screening of adult EEGs is sensitive and efficient. \textit{Neurology}. 83(1):56--64. 2014. doi:10.1212/WNL.0000000000000537.
\bibitem{brogger2018} Br{\o}gger, Jan, Eichele, Tom, Aanestad, Eivind, et al. Visual EEG reviewing times with SCORE EEG. \textit{Clinical Neurophysiology Practice}. 3:59--64. 2018. doi:10.1016/j.cnp.2018.03.002.
\bibitem{kural2020} Kural, Mustafa Aykut, Duez, Lene, Sejer Hansen, Vibeke, et al. Criteria for defining interictal epileptiform discharges in EEG: a clinical validation study. \textit{Neurology}. 94(20):e2139--e2147. 2020. doi:10.1212/WNL.0000000000009439.
\bibitem{halford2015} Halford, Jonathan J., Shiau, D., Desrochers, J. A., Kolls, B. J., Dean, B. C., Waters, C. G., Azar, N. J., Haas, K. F., Kutluay, E., Martz, G. U., Sinha, S. R., Kern, R. T., Kelly, K. M., Sackellares, J. C., LaRoche, S. M. Inter-rater agreement on identification of electrographic seizures and periodic discharges in ICU EEG recordings. \textit{Clinical Neurophysiology}. 126(9):1661--1669. 2015. doi:10.1016/j.clinph.2014.11.008.
\bibitem{jing2020} Jing, Jin, Herlopian, Aline, Karakis, Ioannis, et al. Interrater reliability of experts in identifying interictal epileptiform discharges in electroencephalograms. \textit{JAMA Neurology}. 77(1):49--57. 2020. doi:10.1001/jamaneurol.2019.3531.
\bibitem{bagheri2017} Bagheri, Elham, Dauwels, Justin, Dean, Brian C., et al. Interictal epileptiform discharge characteristics underlying expert interrater agreement. \textit{Clinical Neurophysiology}. 128(10):1994--2005. 2017. doi:10.1016/j.clinph.2017.06.252.
\bibitem{nascimento2022} Nascimento, F{\'a}bio A., Jing, Jin, Beniczky, S{\'a}ndor, et al. One EEG, one read: a manifesto towards reducing interrater variability among experts. \textit{Clinical Neurophysiology}. 133:68--70. 2022. doi:10.1016/j.clinph.2021.10.007.
\bibitem{li2025} Li, Jun, et al. Expert-level detection of epilepsy markers in EEG on short and long timescales. \textit{NEJM AI}. 2(7). 2025. doi:10.1056/AIoa2401221.
\bibitem{barnett2024} Barnett, Alina Jade, et al. Improving clinician performance in classifying EEG patterns on the ictal-interictal injury continuum using interpretable machine learning. \textit{NEJM AI}. 1(6). 2024. doi:10.1056/AIoa2300331.
\bibitem{furbass2015} F{\"u}rbass, F., Ossenblok, P., Hartmann, M., Perko, H., Skupch, A., Lindinger, G., et al. Prospective multi-center study of an automatic online seizure detection system for epilepsy monitoring units. \textit{Clinical Neurophysiology}. 126(6):1124--1131. 2015. doi:10.1016/j.clinph.2014.09.023.
\bibitem{scheuer2021} Scheuer, Mark L., Wilson, Scott B., Antony, Arun, Ghearing, Gena, Urban, Alexandra, Bagi{\'c}, Anto I. Seizure detection: interreader agreement and detection algorithm assessments using a large dataset. \textit{Journal of Clinical Neurophysiology}. 38(5):439--447. 2021. doi:10.1097/WNP.0000000000000709.
\bibitem{beniczky2013} Beniczky, S{\'a}ndor, Aurlien, Harald, Br{\o}gger, Jan C., et al. Standardized computer-based organized reporting of EEG: SCORE. \textit{Epilepsia}. 54(6):1112--1124. 2013. doi:10.1111/epi.12135.
\bibitem{beniczky2017} Beniczky, S{\'a}ndor, Aurlien, Harald, Br{\o}gger, Jan C., et al. Standardized computer-based organized reporting of EEG: SCORE -- second version. \textit{Clinical Neurophysiology}. 128(11):2334--2346. 2017. doi:10.1016/j.clinph.2017.07.418.
\bibitem{tveit2023} Tveit, Jesper, Aurlien, Harald, Plis, Sergey, Calhoun, Vince D., Tatum, William O., Schomer, Donald L., et al. Automated interpretation of clinical electroencephalograms using artificial intelligence. \textit{JAMA Neurology}. 80(8):805--812. 2023. doi:10.1001/jamaneurol.2023.1645.
\bibitem{kural2022} Kural, Mustafa Aykut, Jing, Jin, F{\"u}rbass, Franz, et al. Accurate identification of EEG recordings with interictal epileptiform discharges using a hybrid approach: artificial intelligence supervised by human experts. \textit{Epilepsia}. 63(5):1064--1073. 2022. doi:10.1111/epi.17206.
\bibitem{lecun2022} LeCun, Yann. A path towards autonomous machine intelligence, version 0.9.2. \textit{OpenReview}. 2022. \url{https://openreview.net/forum?id=BZ5a1r-kVsf}
\bibitem{assran2023} Assran, Mahmoud, Duval, Quentin, Misra, Ishan, Bojanowski, Piotr, Vincent, Pascal, Rabbat, Michael, et al. Self-supervised learning from images with a joint-embedding predictive architecture. \textit{IEEE/CVF Conference on Computer Vision and Pattern Recognition (CVPR)}. 15619--15629. 2023. doi:10.1109/CVPR52729.2023.01499.
\bibitem{yang2023} Yang, Chaoqi, Westover, M. Brandon, Sun, Jimeng. BIOT: biosignal transformer for cross-data learning in the wild. \textit{Advances in Neural Information Processing Systems}. 36:78240--78260. 2023. doi:10.52202/075280-3420.
\bibitem{jiang2024} Jiang, Wei-Bang, Zhao, Li-Ming, Lu, Bao-Liang. Large brain model for learning generic representations with tremendous EEG data in BCI. \textit{International Conference on Learning Representations (ICLR)}. 2024. \url{https://proceedings.iclr.cc/paper_files/paper/2024/hash/47393e8594c82ce8fd83adc672cf9872-Abstract-Conference.html}
\bibitem{wang2024} Wang, Guangyu, Liu, Wenchao, He, Yuhong, Xu, Cong, Ma, Lin, Li, Haifeng. EEGPT: pretrained transformer for universal and reliable representation of EEG signals. \textit{Advances in Neural Information Processing Systems}. 37:39249--39280. 2024. doi:10.52202/079017-1239.
\bibitem{wang2025} Wang, Jiquan, Zhao, Sha, Luo, Zhiling, et al. CBraMod: a criss-cross brain foundation model for EEG decoding. \textit{International Conference on Learning Representations (ICLR)}. 2025. \url{https://openreview.net/forum?id=NPNUHgHF2w}
\bibitem{elouahidi2025} El Ouahidi, Yassine, Lys, Jonathan, Th{\"o}lke, Philipp, et al. REVE: a foundation model for EEG, adapting to any setup with large-scale pretraining on 25,000 subjects. \textit{Advances in Neural Information Processing Systems}. 38:25583--25619. 2025. doi:10.52202/085713-0760.
\bibitem{obeid2016} Obeid, Iyad, Picone, Joseph. The Temple University Hospital EEG data corpus. \textit{Frontiers in Neuroscience}. 10:196. 2016. doi:10.3389/fnins.2016.00196.
\bibitem{kuruppu2026} Kuruppu, Gayal, Wagh, Neeraj, Kremen, Vaclav, Varatharajah, Yogatheesan. EEG foundation models: a critical review of current progress and future directions. \textit{Journal of Neural Engineering}. 23(2):021001. 2026. doi:10.1088/1741-2552/ae4455.
\bibitem{gunasekar2023} Gunasekar, Suriya, Zhang, Yi, Aneja, Jyoti, et al. Textbooks are all you need. \textit{arXiv preprint arXiv:2306.11644}. 2023.
\bibitem{ktena2024} Ktena, Ira, Wiles, Olivia, Albuquerque, Isabela, et al. Generative models improve fairness of medical classifiers under distribution shifts. \textit{Nature Medicine}. 30(4):1166--1173. 2024. doi:10.1038/s41591-024-02838-6.
\bibitem{udandarao2024}
Udandarao, Vishaal, Prabhu, Ameya, Ghosh, Adhiraj, Sharma, Yash, Torr, Philip H. S., Bibi, Adel, et al.
No ``zero-shot'' without exponential data: pretraining concept frequency determines multimodal model performance.
Advances in Neural Information Processing Systems. 37:61735--61792. 2024.
doi:10.52202/079017-1973.
\bibitem{ryali2023} Ryali, Chaitanya, Hu, Yuan-Ting, Bolya, Daniel, Wei, Chen, Fan, Haoqi, Huang, Po-Yao, et al. Hiera: a hierarchical vision transformer without the bells-and-whistles. \textit{Proceedings of the 40th International Conference on Machine Learning, PMLR}. 202:29441--29454. 2023. \url{https://proceedings.mlr.press/v202/ryali23a.html}
\bibitem{zeghidour2022} Zeghidour, Neil, Luebs, Alejandro, Omran, Ahmed, Skoglund, Jan, Tagliasacchi, Marco. SoundStream: an end-to-end neural audio codec. \textit{IEEE/ACM Transactions on Audio, Speech, and Language Processing}. 30:495--507. 2022. doi:10.1109/TASLP.2021.3129994.
\bibitem{defossez2023} D{\'e}fossez, Alexandre, Copet, Jade, Synnaeve, Gabriel, Adi, Yossi. High fidelity neural audio compression. \textit{Transactions on Machine Learning Research}. 2023.
\bibitem{kumar2023} Kumar, Rithesh, Seetharaman, Prem, Luebs, Alejandro, Kumar, Ishaan, Kumar, Kundan. High-fidelity audio compression with improved RVQGAN. \textit{Advances in Neural Information Processing Systems}. 36:27980--27993. 2023. doi:10.52202/075280-1214.
\bibitem{ziyin2020} Ziyin, Liu, Hartwig, Tilman, Ueda, Masahito. Neural networks fail to learn periodic functions and how to fix it. \textit{Advances in Neural Information Processing Systems}. 33. 2020. \url{https://proceedings.neurips.cc/paper/2020/hash/1160453108d3e537255e9f7b931f4e90-Abstract.html}
\bibitem{lipman2023} Lipman, Yaron, Chen, Ricky T. Q., Ben-Hamu, Heli, Nickel, Maximilian, Le, Matt. Flow matching for generative modeling. \textit{International Conference on Learning Representations (ICLR)}. 2023.
\bibitem{liu2023} Liu, Xingchao, Gong, Chengyue, Liu, Qiang. Flow straight and fast: learning to generate and transfer data with rectified flow. \textit{International Conference on Learning Representations (ICLR)}. 2023.
\bibitem{peebles2023} Peebles, William, Xie, Saining. Scalable diffusion models with transformers. \textit{IEEE/CVF International Conference on Computer Vision (ICCV)}. 4195--4205. 2023. doi:10.1109/ICCV51070.2023.00387.
\bibitem{meng2022} Meng, Chenlin, He, Yutong, Song, Yang, Song, Jiaming, Wu, Jiajun, Zhu, Jun-Yan, Ermon, Stefano. SDEdit: guided image synthesis and editing with stochastic differential equations. \textit{International Conference on Learning Representations (ICLR)}. 2022.
\bibitem{balestriero2025} Balestriero, Randall, LeCun, Yann. LeJEPA: provable and scalable self-supervised learning without the heuristics. \textit{arXiv preprint arXiv:2511.08544}. 2025. doi:10.48550/arXiv.2511.08544.
\bibitem{epps1983} Epps, T. W., Pulley, Lawrence B. A test for normality based on the empirical characteristic function. \textit{Biometrika}. 70(3):723--726. 1983. doi:10.1093/biomet/70.3.723.
\bibitem{banville2026} Banville, Hubert, d'Ascoli, St{\'e}phane, Dahan, Simon, Rapin, J{\'e}r{\'e}my, Careil, Marl{\`e}ne, Benchetrit, Yohann, et al. NeuralBench: a unifying framework to benchmark NeuroAI models. \textit{arXiv preprint arXiv:2605.08495}. 2026.
\bibitem{lin2026} Lin, Jun-You, Wu, Ying Choon, Jung, Tzyy-Ping. The identity trap in EEG foundation models: a diagnostic audit. \textit{arXiv preprint arXiv:2606.06647}. 2026.
\bibitem{lee2022} Lee, Yoon Jung, Lee, Jae Yong, Cho, Jae Hoon, Choi, Ji Ho. Interrater reliability of sleep stage scoring: a meta-analysis. \textit{Journal of Clinical Sleep Medicine}. 18(1):193--202. 2022. doi:10.5664/jcsm.9538.
\bibitem{imbach2016} Imbach, Lukas L., Sommerauer, Michael, Poryazova, Rositsa, et al. Bradysomnia in Parkinson's disease. \textit{Clinical Neurophysiology}. 127(2):1403--1409. 2016. doi:10.1016/j.clinph.2015.08.012.
\bibitem{postuma2019} Postuma, Ronald B., Iranzo, Alex, Hu, Michele, H{\"o}gl, Birgit, Boeve, Bradley F., Manni, Raffaele, et al. Risk and predictors of dementia and parkinsonism in idiopathic REM sleep behaviour disorder: a multicenter study. \textit{Brain}. 142(3):744--759. 2019. doi:10.1093/brain/awz030.
\bibitem{schreiner2023} Schreiner, Simon J., Werth, Esther, Ballmer, Leonie, Valko, Philipp O., Schubert, Kai M., Imbach, Lukas L., et al. Sleep spindle and slow wave activity in Parkinson disease with excessive daytime sleepiness. \textit{Sleep}. 46(4):zsac165. 2023. doi:10.1093/sleep/zsac165.
\bibitem{rousseeuw1993} Rousseeuw, Peter J., Croux, Christophe. Alternatives to the median absolute deviation. \textit{Journal of the American Statistical Association}. 88(424):1273--1283. 1993. doi:10.1080/01621459.1993.10476408.
\end{thebibliography}
\end{document}